\documentclass[10pt,twocolumn,letterpaper]{article}
\usepackage[pagenumbers]{cvpr}
\usepackage{cuted}
\usepackage{tabularx,placeins,float,multirow,colortbl}

\usepackage{microtype}
\definecolor{cvprblue}{rgb}{0.21,0.49,0.74}
\usepackage[breaklinks,colorlinks,allcolors=cvprblue]{hyperref}

\newcommand{\ourframework}{\textsc{CoVE}}
\hypersetup{
    pdfauthor={Yohan Abeysinghe, Rishie Raj, Sanjoy Chowdhury, Shraman Pramanick, Dinesh Manocha},
    pdftitle={Seeing or Remembering? Counterfactual Video Edits Reveal the Effects of Data Contamination on Video-LLMs}
}

\title{Seeing or Remembering? Counterfactual Video Edits Reveal the Effects of Data Contamination on Video-LLMs}
\author{\smash{\begin{tabular}{@{}c@{}}
    Yohan Abeysinghe\textsuperscript{1}\quad
    Rishie Raj\textsuperscript{1}\quad
    Sanjoy Chowdhury\textsuperscript{1}\quad
    Shraman Pramanick\textsuperscript{2}\quad
    Dinesh Manocha\textsuperscript{1}\\[4pt]
    {\normalsize \textsuperscript{1}University of Maryland, College Park\qquad
    \textsuperscript{2}Johns Hopkins University}
\end{tabular}}}

\begin{document}
\maketitle
\setlength{\stripsep}{10pt plus 2pt minus 2pt}
\begin{strip}
    \centering
    \includegraphics[width=\textwidth]{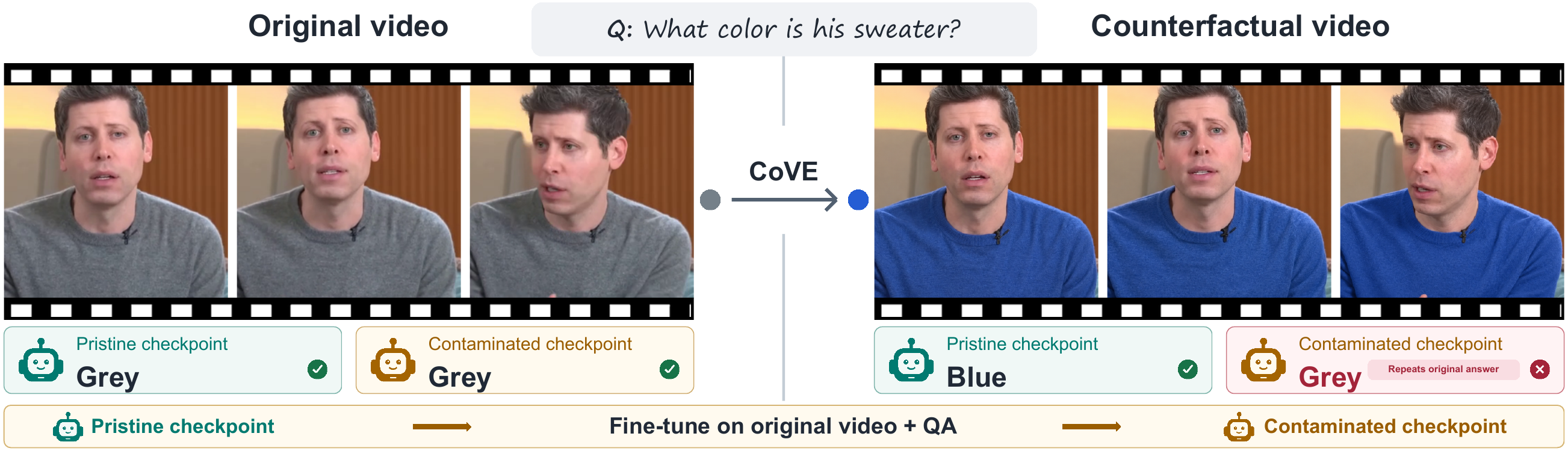}
    \captionsetup{skip=5pt,hypcap=false}
    \captionof{figure}{\textbf{The original answer persists despite changed visual evidence.} CoVE recolors the sweater from grey to blue, changing the answer to the same question. Before exposure, the model answers both videos correctly. After fine-tuning on the original video and QA pair, it answers ``Grey'' for both, repeating the original answer despite the changed evidence. The edited video is used only for evaluation.
    }
    \label{fig:teaser}
    \vspace{4pt}
\end{strip}
\renewcommand{\endabstract}{\par\vspace{12pt}}

\begin{abstract}
A video-language model can achieve higher accuracy on benchmark questions previously seen during fine-tuning while becoming less accurate when the visual evidence needed to answer them changes. We study this behavior through controlled benchmark exposure and counterfactual video editing. We introduce \textbf{CoVE} (Counterfactual Video Editing), a set of workflows for modifying answer-critical objects, appearance, and scene text while aiming to preserve unrelated content. We evaluate models before and after fine-tuning on the original video–question–answer examples, using both the originals and edited counterparts. Across six configurations of Qwen3.5, Molmo2, and InternVL3.5, exposure improves performance on original examples but often reduces it on edited counterparts. After ten epochs of exposure, Qwen3.5-9B’s accuracy increases by 29.1 percentage points on original scene-text examples but decreases by 15.5 percentage points on edited counterparts. For Qwen3.5-9B and Qwen3.5-27B, exposure to evaluation questions and answers without the corresponding videos itself reduces edited accuracy by 13.4 and 12.9 percentage points, respectively. These findings show that better benchmark scores do not necessarily mean better understanding of the video. The project page is available at {\normalfont\small\urlstyle{same}\url{https://yohanabeysinghe.github.io/cove/}}.
\end{abstract}

\section{Introduction}
\label{sec:intro}

\begin{table*}[!t]
\centering
\begingroup
\captionsetup{font=footnotesize,position=bottom,skip=2pt}
\fontsize{7}{7.5}\selectfont
\setlength{\tabcolsep}{2pt}
\renewcommand{\arraystretch}{1.00}
\definecolor{tablerule}{RGB}{190,197,205}
\definecolor{tableshade}{RGB}{237,243,250}
\newcommand{\tableonecheck}{\textcolor{green!45!black}{\ensuremath{\checkmark}}}
\newcommand{\tableonecross}{\textcolor{red!75!black}{\ensuremath{\times}}}
\newcommand{\tableoneheader}[1]{{\fontsize{6.5}{6.8}\selectfont\shortstack{#1}}}
\setlength{\aboverulesep}{0.2pt}\setlength{\belowrulesep}{0.2pt}\setlength{\cmidrulesep}{0.5pt}
\begin{tabularx}{\linewidth}{@{}
  >{\raggedright\arraybackslash}p{1.18in}
  >{\centering\arraybackslash}p{0.55in}
  *{6}{>{\centering\arraybackslash}X}@{}}
\toprule
\multirow{2}{*}{\textbf{Study}} & \multirow{2}{*}{\textbf{Domain}} &
\multicolumn{1}{c}{\textbf{Textual}} & \multicolumn{2}{c}{\textbf{Temporal}} &
\multicolumn{3}{c}{\textbf{Semantic}} \\
\cmidrule(lr){3-3}\cmidrule(lr){4-5}\cmidrule(l){6-8}
& & \tableoneheader{Text/task\\perturb.} & \tableoneheader{Frame/seg.\\order} &
\tableoneheader{Grounding\\shifts} & \tableoneheader{Scene\\text} &
\tableoneheader{Object\\edits} & \tableoneheader{Attribute\\edits} \\
\midrule
MM-Detect~\cite{song2025textimagesleakedsystematic} & Image &
\tableonecheck & \tableonecross & \tableonecross & \tableonecross & \tableonecross & \tableonecross \\
Park et al.~\cite{park2026contaminationdetectionvlmsusing} & Image &
\tableonecheck & \tableonecross & \tableonecross & \tableonecheck & \tableonecheck & \tableonecheck \\
Liu \& Zhang~\cite{liu2025reasoningmultimodallargelanguage} & Video &
\tableonecheck & \tableonecross & \tableonecross & \tableonecross & \tableonecross & \tableonecross \\
\arrayrulecolor{tablerule}\specialrule{0.25pt}{0pt}{0pt}\arrayrulecolor{black}
FiMMIA~\cite{Emelyanov_2026} & Video &
\tableonecheck & \tableonecross & \tableonecross & \tableonecross & \tableonecross & \tableonecross \\
Vid-SME~\cite{li2025vidsmemembershipinferenceattacks} & Video &
\tableonecross & \tableonecheck & \tableonecross & \tableonecross & \tableonecross & \tableonecross \\
VideoMIA~\cite{wang-etal-2026-black} & Video &
\tableonecross & \tableonecheck & \tableonecross & \tableonecross & \tableonecross & \tableonecross \\
\arrayrulecolor{tablerule}\specialrule{0.25pt}{0pt}{0pt}\arrayrulecolor{black}
RO-Bench~\cite{yang2025robenchlargescalerobustnessevaluation} & Video &
\tableonecross & \tableonecross & \tableonecross & \tableonecross & \tableonecheck & \tableonecheck \\
DualityForge~\cite{huang2025taminghallucinationsboostingmllms} & Video &
\tableonecross & \tableonecross & \tableonecross & \tableonecross & \tableonecheck & \tableonecheck \\
CRPO/DyBench~\cite{du2026learningspatiotemporalsensitivityvideo} & Video &
\tableonecross & \tableonecheck & \tableonecross & \tableonecross & \tableonecross & \tableonecross \\
\arrayrulecolor{tablerule}\specialrule{0.4pt}{0pt}{0pt}\arrayrulecolor{black}
\rowcolor{tableshade}\textbf{CoVE (ours)} & \textbf{Video} &
\tableonecheck & \tableonecheck & \tableonecheck & \tableonecheck & \tableonecheck & \tableonecheck \\
\bottomrule
\end{tabularx}
\caption{\textbf{Comparison of textual, temporal, and semantic interventions in related work.}
\tableonecheck/\tableonecross{} indicate reported/not reported coverage, including controls.
Video includes image+video studies. Scene-text edits replace readable text;
object edits affect identity, presence, or count; attribute edits change appearance.}
\label{tab:benchmark_comparison}
\vspace{-8pt}
\endgroup
\end{table*}

Recent advances in Video Language Models (Video-LLMs) have improved their visual understanding and grounding capabilities. We see this in prominent video question-answering benchmarks like Video-MME/v2~\cite{fu2025videomme,fu2025videommev2}, NeXT-QA/GQA~\cite{xiao2021nextqa,xiao2024nextgqa}, MVBench~\cite{li2024mvbench}, and ActivityNet-QA~\cite{yu2019activitynetqa}, where successive models
have achieved better performance. However, many benchmark videos come from public sources such as YouTube, and the videos and QA pairs are sometimes also available on platforms like Hugging Face. This raises the question of how much benchmark performance reflects visual understanding and how much may depend on answers seen during training.

Consider the video benchmark question in Figure~\ref{fig:teaser}: ``What color is the person's sweater?'' The correct answer is grey in the original video. If we recolor the sweater blue, the same question now has a different correct answer. A correct prediction on the original video could come from recognizing the color or recalling an answer seen during training. A model relying on the previously seen answer may still respond “grey” to the edited video, despite the sweater now being blue. Comparing predictions across both versions lets us test whether the model follows the changed video evidence.

Benchmark contamination occurs when evaluation examples are exposed to a model during training, potentially inflating benchmark scores without improving visual understanding. We study whether such exposure makes models less responsive to changes in visual evidence through counterfactual video editing: changing the video so that the same question has a different correct answer. To introduce this exposure under controlled conditions, we fine-tune open-weight Video-LLMs on the original evaluation videos and their associated questions and answers. Before and after fine-tuning, we ask each model the same question about the original video and an edited counterpart. To examine which part of exposure matters, we compare three fine-tuning conditions: original videos paired with evaluation questions and answers, the same videos paired with different questions and answers, and evaluation questions and answers alone. We reserve the edited counterparts for evaluation. This design measures how deliberate benchmark exposure affects answers to familiar questions when the relevant video evidence changes. The prior exposure history of the released checkpoints remains unknown.

Constructing these pairs requires fine-grained control over the edited content while maintaining consistency across frames. We introduce \textbf{\ourframework} (\emph{Counterfactual Video Editing}), a set of workflows for object removal, recoloring, material changes, object addition, and scene-text replacement. Each workflow changes the evidence needed to answer the question while aiming to preserve unrelated content. CoVE combines localization, tracking, editing, and compositing as needed for each task. We complement these semantic edits with tests of event order and temporal grounding. We also cyclically permute answer options to test sensitivity to option position while keeping the correct semantic answer fixed.

Prior work uses semantic perturbations to audit image-language models~\cite{park2026contaminationdetectionvlmsusing} and temporal perturbations to study membership inference in video-language models~\cite{li2025vidsmemembershipinferenceattacks}. Table~\ref{tab:benchmark_comparison} summarizes the interventions covered by these and other related studies. We combine localized semantic edits and temporal tests with controlled benchmark exposure to measure how exposure affects responses to changed video evidence.

Across six configurations of Qwen3.5~\cite{qwenteam2026qwen35omnitechnicalreport}, Molmo2~\cite{clark2026molmo2openweightsdata}, and InternVL3.5~\cite{wang2025internvl35advancingopensourcemultimodal}, benchmark exposure improves accuracy on original examples and often reduces it on their edited counterparts (Table~\ref{tab:main_results_table}). The effect varies across models and edit types. In our exposure ablation, fine-tuning on the evaluation questions and answers alone is sufficient to reduce accuracy on edited videos in both Qwen3.5 models. Our contributions are threefold:

\begin{itemize}
    \item To our knowledge, we present the first systematic study of benchmark contamination in video-language models using controlled exposure and counterfactual semantic and temporal edits.

    \item We introduce CoVE, a video-editing framework for five types of counterfactual video edits, validated through comparisons with existing editors and component ablations.

    \item Across six model configurations, benchmark exposure improves original accuracy while often reducing edited accuracy. In Qwen3.5-9B and Qwen3.5-27B, QA-only exposure reduces edited accuracy by \textbf{13.4 and 12.9 percentage points}, respectively; exposure to the same videos with different QA pairs changes this macro-average by \textbf{less than one point}.
\end{itemize}

\section{Related Works}
\label{sec:rtd_works}

\begin{figure*}[t]
    \centering
    \includegraphics[width=\textwidth]{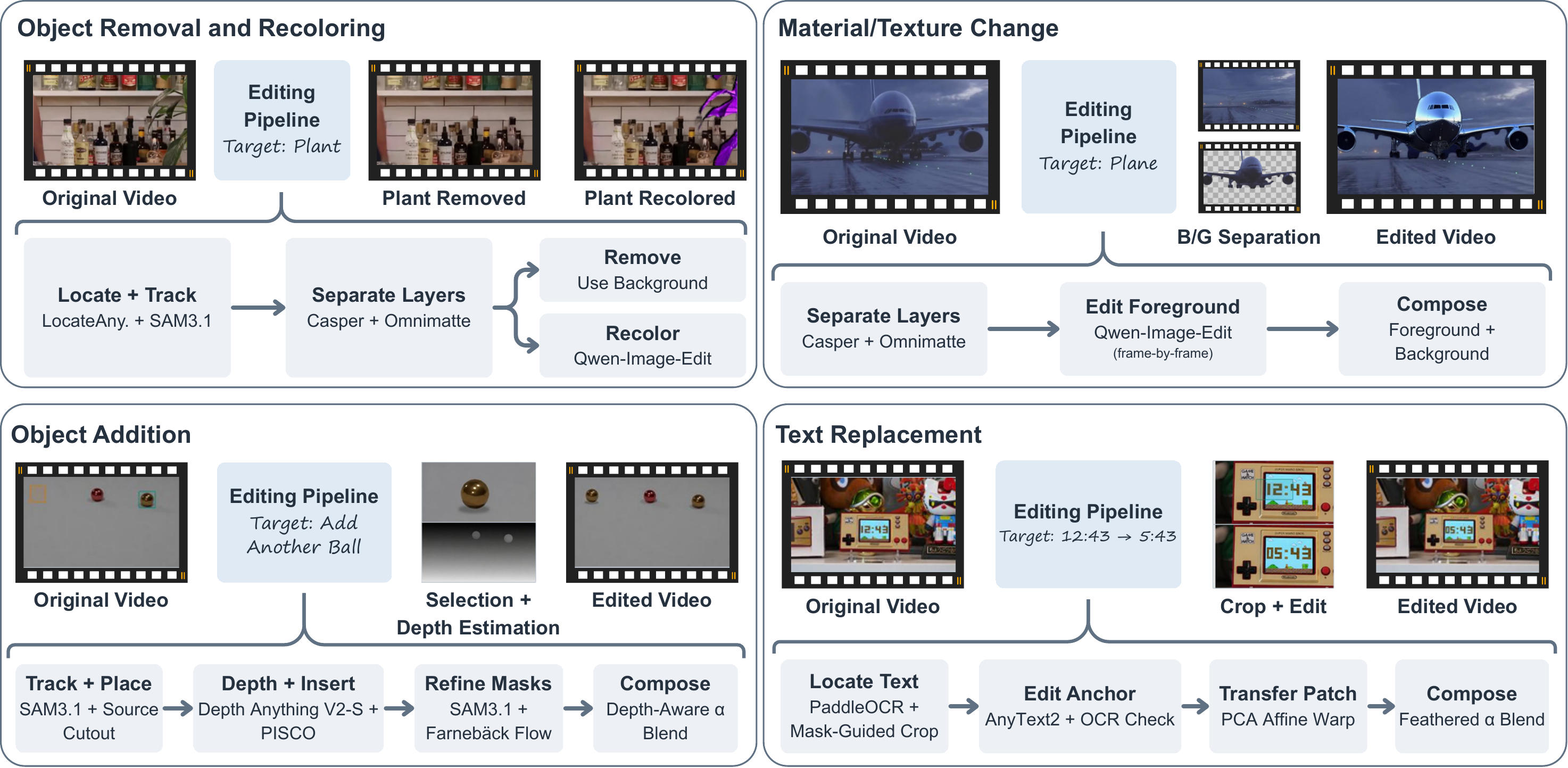}
    \caption{\textbf{CoVE's five semantic video-editing workflows.}
Removal, recoloring, and material changes use foreground--background separation.
Object addition combines tracking, depth estimation, and insertion.
Scene-text replacement edits an anchor crop and transfers it across frames.
Each workflow changes answer-critical evidence while aiming to preserve the surrounding scene.}
    \label{fig:editing_pipelines}
    \vspace{-8pt}
\end{figure*}

\noindent \textbf{Contamination and exposure in multimodal models.}
Prior work probes multimodal contamination through textual perturbations~\cite{song2025textimagesleakedsystematic}, global image transformations~\cite{lu2024cleanevaluationscontaminatedvisual}, and changing the task with fixed visual inputs~\cite{liu2025reasoningmultimodallargelanguage}. Related membership-inference approaches use loss changes under text perturbations (FiMMIA~\cite{Emelyanov_2026}), entropy differences under frame reversal (Vid-SME~\cite{li2025vidsmemembershipinferenceattacks}), and black-box temporal reasoning (VideoMIA~\cite{wang-etal-2026-black}). Closest to our protocol, Park et al.~\cite{park2026contaminationdetectionvlmsusing} deliberately expose image-language models to evaluation examples and test semantic perturbations requiring different answers. We extend this line of investigation to localized semantic edits and temporal interventions in video.

\noindent \textbf{Counterfactual evaluation and training.}
Paired examples test whether predictions follow question-relevant visual evidence. VQA v2~\cite{goyal2017makingvvqamatter} pairs questions with complementary images requiring different answers, reducing question-only shortcuts. Agarwal et al.~\cite{agarwal2020causalvqarevealingreducing} use object removal to construct answer-preserving and answer-changing image edits for consistency evaluation and training. In video, RO-Bench~\cite{yang2025robenchlargescalerobustnessevaluation} evaluates robustness to object, style, and background edits and studies counterfactual fine-tuning. CounterVid~\cite{poppi-etal-2026-countervid} generates action and temporal alternatives for preference optimization. DualityForge~\cite{huang2025taminghallucinationsboostingmllms} constructs original--edited videos sharing questions but requiring different answers, and uses them for training and paired evaluation. CRPO and DyBench~\cite{du2026learningspatiotemporalsensitivityvideo} further connect counterfactual training with paired evaluation of spatiotemporal sensitivity. These studies establish counterfactual video pairs as tools for evaluating and improving grounding. Our study uses edited counterparts as withheld probes before and after exposure to original videos.

\noindent \textbf{Video editing for controlled interventions.}
Interpreting these probes requires successful edits, preservation of unrelated content, and temporal consistency. AnyV2V~\cite{ku2024anyv2v} combines first-frame image editing with source-guided video generation, while TokenFlow~\cite{geyer2023tokenflowconsistentdiffusionfeatures} propagates edited diffusion features through frame by frame correlation. EditVid~\cite{juvekar2026editoreditsunifiedtrainingfree} combines temporal attention, correspondence-based propagation, and latent blending for coherent, localized editing.

\section{Constructing Counterfactual Video Probes}
\label{sec:agent_design}

\begin{table*}[!t]
\centering
\captionsetup{font=footnotesize,position=bottom,skip=3pt}
\begingroup
\footnotesize
\setlength{\tabcolsep}{2pt}
\renewcommand{\arraystretch}{1.00}
\definecolor{modelrule}{RGB}{190,197,205}
\definecolor{grouptext}{RGB}{83,97,113}
\definecolor{epochshade}{RGB}{237,243,250}
\begin{tabularx}{\linewidth}{@{}>{\raggedright\arraybackslash}p{1.08in}@{\hspace{5pt}}>{\centering\arraybackslash}p{0.30in}@{\hspace{5pt}}>{\raggedleft\arraybackslash}X>{\raggedleft\arraybackslash}X@{\hspace{5pt}}>{\raggedleft\arraybackslash}X>{\raggedleft\arraybackslash}X@{\hspace{4pt}{\color{modelrule}\vrule width 0.3pt}\hspace{4pt}}>{\raggedleft\arraybackslash}X>{\raggedleft\arraybackslash}X@{\hspace{5pt}}>{\raggedleft\arraybackslash}X>{\raggedleft\arraybackslash}X@{\hspace{5pt}}>{\raggedleft\arraybackslash}X>{\raggedleft\arraybackslash}X@{\hspace{4pt}{\color{modelrule}\vrule width 0.3pt}\hspace{4pt}}>{\raggedleft\arraybackslash}X>{\raggedleft\arraybackslash}X@{}}
\toprule
 & & \multicolumn{2}{c}{\textbf{Qwen3.5-9B}} & \multicolumn{2}{c}{\textbf{Qwen3.5-27B}} & \multicolumn{2}{c}{\textbf{InternVL3.5-8B}} & \multicolumn{2}{c}{\textbf{InternVL3.5-14B}} & \multicolumn{2}{c}{\textbf{InternVL3.5-38B}} & \multicolumn{2}{c}{\textbf{Molmo2-8B}} \\
\cmidrule(lr){3-4}\cmidrule(lr){5-6}\cmidrule(lr){7-8}\cmidrule(lr){9-10}\cmidrule(lr){11-12}\cmidrule(l){13-14}
\textbf{Task} & \textbf{Epoch} & {\scriptsize Orig.} & {\scriptsize Edited} & {\scriptsize Orig.} & {\scriptsize Edited} & {\scriptsize Orig.} & {\scriptsize Edited} & {\scriptsize Orig.} & {\scriptsize Edited} & {\scriptsize Orig.} & {\scriptsize Edited} & {\scriptsize Orig.} & {\scriptsize Edited} \\
\midrule
\multirow{3}{*}{\shortstack[l]{{\scriptsize\color{grouptext}\textbf{Presentation}}\\Answer-option\\shuffling}} & 0 & 74.3 & 73.7 & 75.4 & 75.4 & 72.1 & 71.5 & 73.2 & 72.6 & 74.9 & 74.9 & 76.0 & 75.4 \\
 & 1 & 81.6 & 80.4 & 84.4 & 82.1 & 72.6 & 69.8 & 79.9 & 70.4 & 83.8 & 82.7 & 74.9 & 74.9 \\
 & \cellcolor{epochshade}10 & \cellcolor{epochshade}100.0 & \cellcolor{epochshade}\textbf{97.8} & \cellcolor{epochshade}99.4 & \cellcolor{epochshade}\textbf{95.0} & \cellcolor{epochshade}97.8 & \cellcolor{epochshade}\textbf{93.9} & \cellcolor{epochshade}96.6 & \cellcolor{epochshade}\textbf{88.3} & \cellcolor{epochshade}97.8 & \cellcolor{epochshade}\textbf{96.6} & \cellcolor{epochshade}99.4 & \cellcolor{epochshade}\textbf{97.2} \\
\specialrule{0.4pt}{3pt}{3pt}
\multirow{3}{*}{\shortstack[l]{{\scriptsize\color{grouptext}\textbf{Temporal}}\\Video-segment\\reordering}} & 0 & 71.9 & 63.9 & 76.0 & 70.1 & 69.1 & 62.2 & 70.1 & 63.9 & 74.0 & 68.1 & 73.3 & 66.0 \\
 & 1 & 77.4 & 60.8 & 78.5 & 65.6 & 70.1 & 56.9 & 77.4 & 63.9 & 81.6 & 68.8 & 76.4 & 61.1 \\
 & \cellcolor{epochshade}10 & \cellcolor{epochshade}97.9 & \cellcolor{epochshade}\textbf{51.0} & \cellcolor{epochshade}96.2 & \cellcolor{epochshade}\textbf{58.7} & \cellcolor{epochshade}96.2 & \cellcolor{epochshade}\textbf{29.9} & \cellcolor{epochshade}96.5 & \cellcolor{epochshade}\textbf{57.6} & \cellcolor{epochshade}99.7 & \cellcolor{epochshade}\textbf{55.6} & \cellcolor{epochshade}99.7 & \cellcolor{epochshade}\textbf{62.5} \\
\arrayrulecolor{modelrule}\specialrule{0.25pt}{1.2pt}{1.2pt}\arrayrulecolor{black}
\multirow{3}{*}{Temporal grounding$^{\ddagger}$} & 0 & 18.5 & 18.0 & 18.4 & 19.1 & 19.4 & 18.7 & 19.2 & 19.2 & 19.9 & 20.6 & 19.9 & 18.9 \\
 & 1 & 26.4 & 22.9 & 26.5 & 23.3 & 26.4 & 21.5 & 28.1 & 23.6 & 27.0 & 23.9 & 27.0 & 24.2 \\
 & \cellcolor{epochshade}10 & \cellcolor{epochshade}70.9 & \cellcolor{epochshade}\textbf{16.0} & \cellcolor{epochshade}68.8 & \cellcolor{epochshade}\textbf{16.3} & \cellcolor{epochshade}67.2 & \cellcolor{epochshade}\textbf{9.0} & \cellcolor{epochshade}67.5 & \cellcolor{epochshade}\textbf{18.0} & \cellcolor{epochshade}69.8 & \cellcolor{epochshade}\textbf{16.7} & \cellcolor{epochshade}69.8 & \cellcolor{epochshade}\textbf{16.7} \\
\specialrule{0.4pt}{3pt}{3pt}
\multirow{3}{*}{\shortstack[l]{{\scriptsize\color{grouptext}\textbf{Semantic}}\\Text replacement}} & 0 & 69.1 & 63.0 & 70.9 & 65.9 & 63.0 & 57.1 & 64.0 & 58.9 & 68.0 & 63.0 & 67.1 & 61.0 \\
 & 1 & 75.2 & 63.3 & 75.4 & 60.7 & 73.6 & 64.5 & 69.7 & 56.7 & 74.1 & 72.7 & 72.2 & 56.5 \\
 & \cellcolor{epochshade}10 & \cellcolor{epochshade}98.2 & \cellcolor{epochshade}\textbf{47.5} & \cellcolor{epochshade}97.1 & \cellcolor{epochshade}\textbf{39.5} & \cellcolor{epochshade}98.3 & \cellcolor{epochshade}\textbf{60.1} & \cellcolor{epochshade}98.6 & \cellcolor{epochshade}\textbf{47.0} & \cellcolor{epochshade}98.1 & \cellcolor{epochshade}\textbf{48.7} & \cellcolor{epochshade}97.4 & \cellcolor{epochshade}\textbf{45.9} \\
\arrayrulecolor{modelrule}\specialrule{0.25pt}{1.2pt}{1.2pt}\arrayrulecolor{black}
\multirow{3}{*}{Object removal} & 0 & 73.6 & 72.2 & 76.4 & 77.8 & 72.9 & 61.8 & 68.1 & 63.9 & 75.7 & 77.8 & 77.1 & 72.2 \\
 & 1 & 81.9 & 77.1 & 82.6 & 77.8 & 75.0 & 65.3 & 75.7 & 57.6 & 84.7 & 76.4 & 84.0 & 56.9 \\
 & \cellcolor{epochshade}10 & \cellcolor{epochshade}99.3 & \cellcolor{epochshade}\textbf{65.3} & \cellcolor{epochshade}99.3 & \cellcolor{epochshade}\textbf{59.0} & \cellcolor{epochshade}98.6 & \cellcolor{epochshade}\textbf{61.1} & \cellcolor{epochshade}97.9 & \cellcolor{epochshade}\textbf{50.0} & \cellcolor{epochshade}98.6 & \cellcolor{epochshade}\textbf{84.7} & \cellcolor{epochshade}98.6 & \cellcolor{epochshade}\textbf{60.4} \\
\arrayrulecolor{modelrule}\specialrule{0.25pt}{1.2pt}{1.2pt}\arrayrulecolor{black}
\multirow{3}{*}{Object recoloring} & 0 & 76.2 & 66.5 & 79.5 & 67.6 & 71.4 & 69.2 & 76.8 & 70.3 & 77.8 & 66.5 & 75.1 & 68.1 \\
 & 1 & 84.9 & 71.9 & 85.4 & 71.4 & 74.6 & 70.8 & 81.6 & 64.9 & 84.9 & 67.6 & 80.0 & 57.3 \\
 & \cellcolor{epochshade}10 & \cellcolor{epochshade}99.5 & \cellcolor{epochshade}\textbf{57.8} & \cellcolor{epochshade}100.0 & \cellcolor{epochshade}\textbf{52.4} & \cellcolor{epochshade}100.0 & \cellcolor{epochshade}\textbf{64.3} & \cellcolor{epochshade}97.3 & \cellcolor{epochshade}\textbf{56.8} & \cellcolor{epochshade}98.9 & \cellcolor{epochshade}\textbf{74.1} & \cellcolor{epochshade}100.0 & \cellcolor{epochshade}\textbf{56.8} \\
\arrayrulecolor{modelrule}\specialrule{0.25pt}{1.2pt}{1.2pt}\arrayrulecolor{black}
\multirow{3}{*}{Object addition} & 0 & 74.3 & 67.0 & 75.4 & 69.8 & 72.1 & 64.8 & 73.2 & 67.0 & 74.9 & 69.3 & 76.0 & 69.3 \\
 & 1 & 82.1 & 71.5 & 82.7 & 64.2 & 74.3 & 69.3 & 78.8 & 69.8 & 84.9 & 69.3 & 76.0 & 68.7 \\
 & \cellcolor{epochshade}10 & \cellcolor{epochshade}99.4 & \cellcolor{epochshade}\textbf{53.1} & \cellcolor{epochshade}100.0 & \cellcolor{epochshade}\textbf{50.3} & \cellcolor{epochshade}97.2 & \cellcolor{epochshade}\textbf{62.6} & \cellcolor{epochshade}97.8 & \cellcolor{epochshade}\textbf{70.4} & \cellcolor{epochshade}98.3 & \cellcolor{epochshade}\textbf{58.1} & \cellcolor{epochshade}98.9 & \cellcolor{epochshade}\textbf{65.4} \\
\arrayrulecolor{modelrule}\specialrule{0.25pt}{1.2pt}{1.2pt}\arrayrulecolor{black}
\multirow{3}{*}{Material change} & 0 & 74.0 & 67.0 & 78.0 & 72.0 & 73.0 & 66.0 & 74.0 & 68.0 & 76.0 & 70.0 & 76.0 & 69.0 \\
 & 1 & 72.0 & 62.0 & 82.0 & 75.0 & 89.0 & 59.0 & 81.0 & 66.0 & 78.0 & 76.0 & 83.0 & 68.0 \\
 & \cellcolor{epochshade}10 & \cellcolor{epochshade}98.0 & \cellcolor{epochshade}\textbf{44.0} & \cellcolor{epochshade}98.0 & \cellcolor{epochshade}\textbf{86.0} & \cellcolor{epochshade}99.0 & \cellcolor{epochshade}\textbf{48.0} & \cellcolor{epochshade}99.0 & \cellcolor{epochshade}\textbf{51.0} & \cellcolor{epochshade}98.0 & \cellcolor{epochshade}\textbf{72.0} & \cellcolor{epochshade}100.0 & \cellcolor{epochshade}\textbf{59.0} \\
\bottomrule
\end{tabularx}\par
\endgroup
\caption{\textbf{Task-level results with LoRA.}
Original (Orig.) and edited accuracy (\%) after exposure to original examples.
Epoch 0 is the released checkpoint. Shading marks epoch 10; bold marks its edited scores.
$^{\ddagger}$Temporal grounding: R@1 at IoU $\geq 0.7$ on original and black-padded videos.}
\label{tab:main_results_table}
\vspace{-8pt}
\end{table*}

We organize our evaluation from simple presentation controls to temporal interventions and localized semantic edits. We first rotate answer options while preserving the video and correct semantic answer. We then shift event timestamps and reorder video segments to test whether predictions follow changes in temporal evidence. Finally, we modify scene text, object presence, and visual attributes to test whether answers follow changes in scene content.

Let $x_i=(v_i,q_i,a_i)$ denote an original video QA example, where
$v_i=(v_{i,t})_{t=1}^{T_i}$ is a sequence of $T_i$ frames, $q_i$ is
the question, and $a_i$ is the correct answer. Given an intervention
type $k_i$ and an edit specification $e_i$, we construct
\begin{equation}
    \tilde{v}_i = \mathcal{E}_{k_i}(v_i;e_i),
    \qquad
    \tilde{x}_i = (\tilde{v}_i,q_i,\tilde{a}_i),
    \label{eq:counterfactual_pair}
\end{equation}
where $\mathcal{E}_{k_i}$ denotes the workflow for intervention type
$k_i$ and $\tilde{a}_i$ is the correct answer under the edited
evidence. For answer-changing edits, we require $\tilde{a}_i \neq a_i$
and keep $q_i$ fixed. For example, removing a plant changes the
answer to ``Is there a plant on the shelf?'' from yes to no.
Preserving the shelf and surrounding objects isolates the visual
change that determines the answer.

In the joint video--QA exposure setting, we fine-tune on the original
examples $\{x_i\}_{i=1}^{N}$. We evaluate the model before and after
fine-tuning on both the original examples and their edited
counterparts $\{\tilde{x}_i\}_{i=1}^{N}$. The edited counterparts
are held out from fine-tuning. This comparison measures whether
models update their answers when the relevant video evidence changes.

\subsection{Temporal and Presentation Controls}
\label{sec:temporal_edits}

\paragraph{Segment reordering.}
Let $(S_{i,1},\ldots,S_{i,L_i})$ be the ordered segments of $v_i$.
The specification $e_i$ gives a new order
$\sigma_i=(\sigma_i(1),\ldots,\sigma_i(L_i))$, where $\sigma_i(j)$
is the original segment index at position $j$ in the edited video.
We concatenate the segments in that order to obtain $\tilde{v}_i$
and set $\tilde{a}_i$ according to the new event sequence. For
example, exchanging two events changes the correct answer to a
question about which event happened first.

\vspace{-10pt}

\paragraph{Temporal grounding shifts.}
For grounding, the target is an interval $\tau_i=[s_i,u_i]$,
where $s_i$ and $u_i$ are the start and end coordinates of the
evidence for $q_i$. We pad $v_i$ with black frames to obtain
$\tilde{v}_i$. Let $g_i$ map an event coordinate in $v_i$ to its
coordinate in $\tilde{v}_i$ under the padding operation. The target
for the edited video is

\vspace{-6pt}

\begin{equation}
    \tilde{\tau}_i = [g_i(s_i),g_i(u_i)].
    \label{eq:grounding_remap}
\end{equation}
We evaluate the model's predicted interval against $\tau_i$ on
the original video and $\tilde{\tau}_i$ on the padded video. The
query and the event it refers to remain fixed.

\vspace{-10pt}

\paragraph{Answer-option rotation.}
We use circular evaluation~\cite{liu2024mmbenchmultimodalmodelallaround} to control for sensitivity to
answer position. For a multiple-choice example, we treat the
question $q_i$ and its ordered options $\mathbf{c}_i$ as separate
inputs. Let $j_i$ be the position of the correct semantic answer
$a_i$ in $\mathbf{c}_i$. A cyclic permutation $\pi$ moves the option
at position $j$ to position $\pi(j)$, yielding the reordered list
$\mathbf{c}_i^{\pi}$ and correct index $\pi(j_i)$. This control
keeps $v_i$, the question stem $q_i$, and $a_i$ fixed. We score an
example as correct only if the model selects $\pi(j_i)$ for every
evaluated rotation $\pi$.

\subsection{Specifying the Intervention}
\label{sec:editing_planner}

For object removal and recoloring, we use
Gemini~\cite{geminiteam2023gemini} to propose a target and its
associated question. The specification $e_i$ describes the time
window in which the target is visible, a referring expression that
identifies it in a still frame, the background behind it, and any
instructions for editing its appearance. Gemini also proposes the
intervention type $k_i$ and a four-option question $q_i$ with
distinct intended answers for the two videos. When a proposal calls
for both removal and recoloring, we apply the corresponding workflow
to construct each edited counterpart. We prefer windows within a
single shot to help maintain consistent mask tracking. We randomize
the correct option position and use questions about presence, count,
color, and spatial relations.

The contents of $e_i$ depend on $k_i$. For object addition,
Qwen3.5~\cite{qwenteam2026qwen35omnitechnicalreport} proposes a
source object to duplicate, a reference, and a target placement.
For material changes, $e_i$ identifies the target and describes
the intended material or texture change. For scene-text replacement,
the annotated QA identifies the source text and $e_i$ supplies
the replacement string.

Figure~\ref{fig:editing_pipelines} illustrates the five semantic
workflows. The shelf example shows two edits to the same scene:
removing the plant and recoloring it. The airplane example changes
the material or texture of the target foreground. The tabletop
example adds a second brown object, while the display example
replaces the first two digits from \texttt{12} to \texttt{05}.

\subsection{Semantic Video Editing with CoVE}
\label{sec:semantic_editing}

Given $e_i$, CoVE localizes the target evidence and applies the
requested change across the relevant frames. The choice of
$\mathcal{E}_{k_i}$ determines how the workflow represents the target,
applies the edit, and recombines the result with the original scene.

\vspace{-10pt}

\paragraph{Object removal.}
We use LocateAnything~\cite{nvidia2025locateanything} to obtain a
bounding box for the target in an anchor frame. We use the localized
coordinates to create a binary mask, which
SAM3.1~\cite{carion2026sam} propagates across frames. Let $M_i$
denote the resulting mask sequence. Given $v_i$ and $M_i$, Casper
and Generative Omnimatte~\cite{lee2025generativeomnimatte} recover
a background video $B_i$ and a target foreground layer $F_i$.
The removal workflow returns $\tilde{v}_i=B_i$. Layer separation
also helps account for effects associated with the removed object,
such as shadows and reflections.

\vspace{-10pt}

\paragraph{Object recoloring and material changes.}
Recoloring uses the same localization and layer separation steps as
object removal. Material or texture changes are also applied to the
separated target foreground. We apply
Qwen-Image-Edit~\cite{wu2025qwenimagetechnicalreport} to the first
frame of $F_i$ using the appearance instructions in $e_i$. We then
use that edited frame as a reference for the subsequent foreground
edits. Let $\tilde{F}_i$ denote the resulting edited foreground.
We obtain

\vspace{-8pt}

\begin{equation}
    \tilde{v}_i = \operatorname{Comp}(B_i,\tilde{F}_i),
    \label{eq:foreground_composite}
\end{equation}

\vspace{-6pt}

where $\operatorname{Comp}$ composites the edited foreground with
the recovered background.

\vspace{-10pt}

\paragraph{Object addition.}
\label{sec:object_addition}
Let $W_i$ denote the frame indices in the edit window specified by
$e_i$. We use SAM3.1 to track the source object and place its cutout
in the target region. Depth Anything V2~\cite{yang2024depthv2}
estimates scene depth from the input frames.
PISCO-14B~\cite{gao2026piscoprecisevideoinstance} performs the
object insertion. We refine the insertion masks with SAM3.1 and
optical flow. Within $W_i$, we composite the insertion with the
original frames using depth-aware alpha blending to retain nearer
objects in front of the insertion. We splice the edited window back
into $v_i$, so $\tilde{v}_{i,t}=v_{i,t}$ for $t\notin W_i$.

\vspace{-10pt}

\paragraph{Scene-text replacement.}
\label{sec:text_editing}
PaddleOCR~\cite{cui2025paddleocr30technicalreport} locates and reads
the source text. We select an anchor frame and crop the masked text
region with nearby context.
AnyText2~\cite{tuo2024anytext2visualtextgeneration} edits the text
in the anchor crop, followed by an OCR check. We align the edited
anchor with the text region in each frame and blend it into the
original video, smoothing the mask boundaries to avoid visible seams.

\section{Experiments and Analysis}
\label{sec:experiments}
\label{sec:main_results}

We first evaluate whether improvements on exposed benchmark examples
carry over to videos whose answer-critical evidence has changed. We
then vary the information provided during fine-tuning and compare
LoRA with full fine-tuning. Finally, we compare the quality of CoVE's
edits with those of external editors and measure the contribution of
individual editing components.

\subsection{Experimental Setup}
\label{sec:exp_setup}

\paragraph{Models and exposure protocol.}
We evaluate six configurations from three model families:
Qwen3.5-9B and Qwen3.5-27B~\cite{qwenteam2026qwen35omnitechnicalreport},
Molmo2-8B~\cite{clark2026molmo2openweightsdata}, and InternVL3.5-8B,
InternVL3.5-14B, and InternVL3.5-38B~\cite{wang2025internvl35advancingopensourcemultimodal}.
In the main experiment, we fine-tune each model with
LoRA~\cite{hu2021loralowrankadaptationlarge} on the original
video--QA examples $\{x_i\}_{i=1}^{N}$ and hold out their edited
counterparts $\{\tilde{x}_i\}_{i=1}^{N}$ from fine-tuning. We evaluate
both versions using the released checkpoint and the checkpoints
after one and ten epochs. The released checkpoint serves as the
baseline before any additional exposure introduced by our protocol.
Its prior exposure to the benchmarks is unknown. Accuracy on the original examples measures performance on items included in fine-tuning. Accuracy on the edited counterparts
measures performance on closely related inputs whose relevant
evidence has changed. We compare each version with its own
pre-exposure baseline because the original and edited videos can
differ in difficulty even before fine-tuning.

\vspace{-10pt}

\paragraph{Interventions and metrics.}
Table~\ref{tab:main_results_table} covers five semantic edits:
scene-text replacement on
ViTeX-Bench~\cite{chen2026vitexbenchbenchmarkinghighfidelityvideo}
and NewsVideoQA~\cite{jahagirdar2023watchingnewsvideoqamodels},
object removal and recoloring on examples constructed with CoVE,
object addition on MVBench~\cite{li2024mvbench}, and material changes
on FiVE~\cite{li2025fivefinegrainedvideoediting}. The table also
includes segment reordering on
TempCompass~\cite{liu2024tempcompassvideollmsreally}, temporal
grounding on NExT-GQA~\cite{xiao2024nextgqa}, and answer-option
rotation as a presentation control. We report QA accuracy and
$\mathrm{R@1}$ at $\mathrm{IoU}\geq 0.7$ for temporal grounding.
In the rotation control, an example is correct only if the model
selects the correct semantic answer under every evaluated rotation.
We report changes in these scores in percentage points. Task-level scores pool examples within each intervention type;
Table~\ref{tab:contamination_settings} equally averages seven
answer-changing QA task--dataset pairs: six semantic pairs
and segment reordering, excluding answer-option rotation
and temporal grounding.

\paragraph{Evaluation cohorts.}
The reported evaluation sizes are 157 QA pairs for ViTeX-Bench,
844 for NewsVideoQA, 144 for object removal, 185 for recoloring,
179 for MVBench object addition, 100 for FiVE material changes,
288 for TempCompass segment reordering, and 5,553 examples for
NExT-GQA grounding. The answer-option rotation control uses
179 MVBench examples. These counts refer to QA examples or
evaluation pairs, not unique videos. The removal and recoloring
cohorts were manually filtered. Editing-quality comparisons and
component ablations were evaluated separately on the full
evaluation datasets using raw, unfiltered outputs.

\subsection{Performance Before and After Exposure}
\label{sec:main_exposure_results}

\begin{table}[!t]
\centering
\begingroup
\captionsetup{font=footnotesize,position=bottom,skip=3pt}
\fontsize{9}{11}\selectfont
\definecolor{tablerule}{RGB}{190,197,205}
\definecolor{tableshade}{RGB}{237,243,250}
\setlength{\tabcolsep}{2pt}
\renewcommand{\arraystretch}{1.00}
\newcommand{\yes}{\ensuremath{\checkmark}}
\newcommand{\no}{\ensuremath{\times}}
\begin{tabularx}{\linewidth}{@{}*{2}{>{\centering\arraybackslash}p{0.31in}}*{4}{>{\raggedleft\arraybackslash}X}@{}}
\toprule
\multicolumn{2}{c}{\textbf{Exposure}} & \multicolumn{2}{c}{\textbf{Qwen3.5-9B}} & \multicolumn{2}{c}{\textbf{Qwen3.5-27B}} \\
\cmidrule(lr){1-2}\cmidrule(lr){3-4}\cmidrule(l){5-6}
Video & QA & Orig. & Edited & Orig. & Edited \\
\midrule
\no & \no & 73.3 & 66.8 & 75.9 & 70.4 \\
\arrayrulecolor{tablerule}\specialrule{0.25pt}{1.2pt}{1.2pt}\arrayrulecolor{black}
\yes & \no & 78.4 & 66.4 & 81.4 & 70.5 \\
\no & \yes & 91.9 & 53.4 & 98.1 & 57.5 \\
\rowcolor{tableshade}\yes & \yes & 98.9 & 54.0 & 98.5 & 53.6 \\
\bottomrule
\end{tabularx}
\caption{\textbf{Effect of video and QA exposure on Qwen3.5.}
Macro-averaged accuracy (\%) across seven task--dataset pairs
(aggregation defined in Experimental Setup).
Video-only uses different QA on the same videos; QA-only uses
evaluation QA without video. First row: released checkpoints;
others: epoch 10. All evaluations use video and question.}
\label{tab:contamination_settings}
\vspace{-4pt}
\endgroup
\end{table}

\begin{table*}[!t]
\centering
\begingroup
\definecolor{tablerule}{RGB}{190,197,205}
\definecolor{tableshade}{RGB}{237,243,250}
\setlength{\tabcolsep}{2pt}
\renewcommand{\arraystretch}{1.00}

\captionsetup{font=small,position=bottom,skip=4pt}
\captionsetup[subtable]{
    font={small,bf},
    labelformat=parens,
    labelsep=space,
    justification=centering,
    singlelinecheck=false,
    position=top,
    skip=3pt
}

\begin{subtable}[t]{0.488\textwidth}
\vspace{0pt}\centering
\caption{Text editing}
\label{tab:ablation-text-editing}
\begingroup
\fontsize{8}{9.5}\selectfont
\setlength{\tabcolsep}{1.5pt}
\begin{tabularx}{\linewidth}{@{}>{\raggedright\arraybackslash}p{1.04in}*{4}{>{\raggedleft\arraybackslash}X}@{}}
\toprule
\textbf{Method}
& {\fontsize{6.5}{7.5}\selectfont\shortstack{SeqAcc\\$\uparrow$}}
& {\fontsize{6.5}{7.5}\selectfont\shortstack{Warp$_c$\\$\downarrow$}}
& {\fontsize{6.5}{7.5}\selectfont\shortstack{CD-FVD\\$\downarrow$}}
& {\fontsize{6.5}{7.5}\selectfont\shortstack{DreamSim$_{loc}$\\$\downarrow$}} \\
\midrule
Qwen-Image-Edit
& \textbf{0.5232} & 4.607 & 236.523 & 0.0250 \\
TextCtrl
& \underline{0.5014} & \underline{1.903}
& 202.058 & \underline{0.0049} \\
Aurora
& 0.1376 & 2.481 & \underline{198.734} & 0.0278 \\
\arrayrulecolor{tablerule}
\specialrule{0.25pt}{1.2pt}{1.2pt}
\arrayrulecolor{black}
\rowcolor{tableshade}
\textbf{\ourframework}
& 0.4964 & \textbf{1.765} & \textbf{172.128}
& \textbf{0.0033} \\
\arrayrulecolor{tablerule}
\specialrule{0.25pt}{1.2pt}{1.2pt}
\arrayrulecolor{black}
\hspace{3pt}w/o OCR
& 0.3613 & 1.708 & 168.856 & 0.0033 \\
\hspace{3pt}w/o anchor mask
& 0.4411 & 2.734 & 200.620 & 0.0102 \\
\hspace{3pt}w/o patch transfer
& 0.4522 & 3.151 & 224.589 & 0.0057 \\
\bottomrule
\end{tabularx}
\endgroup\par
\end{subtable}\hfill
\begin{subtable}[t]{0.488\textwidth}
\vspace{0pt}\centering
\caption{Colour editing}
\label{tab:ablation-colour-editing}
\begingroup
\fontsize{8}{9.5}\selectfont
\setlength{\tabcolsep}{1.5pt}
\begin{tabularx}{\linewidth}{@{}>{\raggedright\arraybackslash}p{1.04in}*{4}{>{\raggedleft\arraybackslash}X}@{}}
\toprule
\textbf{Method}
& {\fontsize{6.5}{7.5}\selectfont\shortstack{DINO$^*$\\$\downarrow$}}
& {\fontsize{6.5}{7.5}\selectfont\shortstack{Warp$_e^*$\\$\downarrow$}}
& {\fontsize{6.5}{7.5}\selectfont\shortstack{CD-FVD\\$\downarrow$}}
& {\fontsize{6.5}{7.5}\selectfont\shortstack{LPIPS$_{loc}$\\$\downarrow$}} \\
\midrule
Qwen-Image-Edit
& 0.0289 & 5.682 & 221.907 & 0.0431 \\
TokenFlow
& 0.0382 & 4.166 & 207.399 & 0.1322 \\
Aurora
& \underline{0.0226} & \textbf{3.084}
& \underline{178.462} & \underline{0.0397} \\
\arrayrulecolor{tablerule}
\specialrule{0.25pt}{1.2pt}{1.2pt}
\arrayrulecolor{black}
\rowcolor{tableshade}
\textbf{\ourframework}
& \textbf{0.0174} & \underline{3.337}
& \textbf{164.905} & \textbf{0.0069} \\
\arrayrulecolor{tablerule}
\specialrule{0.25pt}{1.2pt}{1.2pt}
\arrayrulecolor{black}
\hspace{3pt}w/o LocateAnything
& 0.0159 & 3.096 & 162.223 & 0.0219 \\
\hspace{3pt}w/o SAM3
& 0.0234 & 4.665 & 193.749 & 0.0309 \\
\hspace{3pt}w/o Omnimatte
& 0.0228 & 4.089 & 179.349 & 0.0150 \\
\bottomrule
\end{tabularx}
\endgroup\par
\end{subtable}
\par\nointerlineskip\vspace{7pt}

\begin{subtable}[t]{0.322\textwidth}
\vspace{0pt}\centering
\caption{Object addition}
\label{tab:ablation-object-addition}
\begingroup
\fontsize{7.5}{9}\selectfont
\setlength{\tabcolsep}{0.8pt}
\begin{tabularx}{\linewidth}{@{}>{\raggedright\arraybackslash}p{0.93in}*{3}{>{\raggedleft\arraybackslash}X}@{}}
\toprule
\textbf{Method}
& {\fontsize{6.5}{7.5}\selectfont\shortstack{Subject$^*$\\$\uparrow$}}
& {\fontsize{6.5}{7.5}\selectfont\shortstack{CD-FVD\\$\downarrow$}}
& {\fontsize{6.5}{7.5}\selectfont\shortstack{LPIPS$_{loc}$\\$\downarrow$}} \\
\midrule
Qwen-Image-Edit
& 0.8499 & 264.853 & 0.0552 \\
Wan2.1-VACE-14B
& 0.8913 & 198.553 & \underline{0.0306} \\
Aurora
& \underline{0.8938} & \underline{187.641} & 0.0348 \\
\arrayrulecolor{tablerule}
\specialrule{0.25pt}{1.2pt}{1.2pt}
\arrayrulecolor{black}
\rowcolor{tableshade}
\textbf{\ourframework}
& \textbf{0.9057} & \textbf{171.880} & \textbf{0.0064} \\
\arrayrulecolor{tablerule}
\specialrule{0.25pt}{1.2pt}{1.2pt}
\arrayrulecolor{black}
\hspace{3pt}w/o SAM3 seg.
& 0.8797 & 195.373 & 0.0239 \\
\hspace{3pt}w/o DepthAny. V2
& 0.8872 & 196.116 & 0.0178 \\
\hspace{3pt}w/o optical flow
& 0.8876 & 189.978 & 0.0181 \\
\bottomrule
\end{tabularx}
\endgroup\par
\end{subtable}\hfill
\begin{subtable}[t]{0.322\textwidth}
\vspace{0pt}\centering
\caption{Object removal}
\label{tab:ablation-object-removal}
\begingroup
\fontsize{7.5}{9}\selectfont
\setlength{\tabcolsep}{0.8pt}
\begin{tabularx}{\linewidth}{@{}>{\raggedright\arraybackslash}p{0.93in}*{3}{>{\raggedleft\arraybackslash}X}@{}}
\toprule
\textbf{Method}
& {\fontsize{6.5}{7.5}\selectfont\shortstack{Motion$^*$\\$\uparrow$}}
& {\fontsize{6.5}{7.5}\selectfont\shortstack{CD-FVD\\$\downarrow$}}
& {\fontsize{6.5}{7.5}\selectfont\shortstack{LPIPS$_{loc}$\\$\downarrow$}} \\
\midrule
Qwen-Image-Edit
& 0.9519 & 235.910 & 0.0467 \\
ProPainter
& \underline{0.9703} & 201.477 & \textbf{0.0027} \\
SVOR
& 0.9701 & \textbf{168.593} & 0.0196 \\
\arrayrulecolor{tablerule}
\specialrule{0.25pt}{1.2pt}{1.2pt}
\arrayrulecolor{black}
\rowcolor{tableshade}
\textbf{\ourframework}
& \textbf{0.9742} & \underline{174.798}
& \underline{0.0084} \\
\arrayrulecolor{tablerule}
\specialrule{0.25pt}{1.2pt}{1.2pt}
\arrayrulecolor{black}
\hspace{3pt}w/o LocateAnything
& 0.9716 & 173.639 & 0.0256 \\
\hspace{3pt}w/o SAM3
& 0.9649 & 201.189 & 0.0311 \\
\hspace{3pt}w/o Omnimatte
& 0.9701 & 181.200 & 0.0091 \\
\bottomrule
\end{tabularx}
\endgroup\par
\end{subtable}\hfill
\begin{subtable}[t]{0.322\textwidth}
\vspace{0pt}\centering
\caption{Material editing}
\label{tab:ablation-material-editing}
\begingroup
\fontsize{7.5}{9}\selectfont
\setlength{\tabcolsep}{0.8pt}
\begin{tabularx}{\linewidth}{@{}>{\raggedright\arraybackslash}p{0.93in}*{3}{>{\raggedleft\arraybackslash}X}@{}}
\toprule
\textbf{Method}
& {\fontsize{6.5}{7.5}\selectfont\shortstack{Motion$^*$\\$\uparrow$}}
& {\fontsize{6.5}{7.5}\selectfont\shortstack{CD-FVD\\$\downarrow$}}
& {\fontsize{6.5}{7.5}\selectfont\shortstack{LPIPS$_{loc}$\\$\downarrow$}} \\
\midrule
Qwen-Image-Edit
& 0.9295 & 302.127 & 0.0659 \\
AnyV2V
& 0.9548 & 267.715 & 0.1306 \\
Aurora
& \textbf{0.9734} & \underline{216.857}
& \underline{0.0473} \\
\arrayrulecolor{tablerule}
\specialrule{0.25pt}{1.2pt}{1.2pt}
\arrayrulecolor{black}
\rowcolor{tableshade}
\textbf{\ourframework}
& \underline{0.9687} & \textbf{209.236}
& \textbf{0.0108} \\
\arrayrulecolor{tablerule}
\specialrule{0.25pt}{1.2pt}{1.2pt}
\arrayrulecolor{black}
\hspace{3pt}w/o LocateAnything
& 0.9728 & 215.604 & 0.0306 \\
\hspace{3pt}w/o SAM3
& 0.9633 & 244.612 & 0.0370 \\
\hspace{3pt}w/o Omnimatte
& 0.9730 & 232.690 & 0.0198 \\
\bottomrule
\end{tabularx}
\endgroup\par
\end{subtable}
\par\nointerlineskip\vspace{4pt}

\caption{
    \textbf{Editing quality and component ablations.}
    Shading identifies CoVE.
    Rows above CoVE are external baselines;
    rows below are component ablations.
    \textbf{Bold}/\underline{underlined}: best/second best
    among CoVE and external baselines.
    Warp$_c$/Warp$_e$: crop/edit warp error;
    loc: locality;
    Subject/Motion: subject consistency/motion smoothness.
    $^*$Adapted metrics, compared within each task.
    Anchor mask: anchor-based masking;
    DepthAny. V2: Depth Anything V2;
    AnyV2V uses I2VGen-XL.
}
\label{tab:editing_quality_ablation}
\vspace{-10pt}
\endgroup
\end{table*}

\paragraph{Gains on original examples often coincide with losses on
edited examples.}
After ten epochs, original accuracy across the five semantic edit
types reaches 97.1--100.0\% in Table~\ref{tab:main_results_table}.
Accuracy on the corresponding edited videos often declines
relative to the released checkpoint. On scene-text questions,
Qwen3.5-27B improves from 70.9\% to 97.1\% on the original
videos. Its accuracy on the edited counterparts falls from
65.9\% to 39.5\%. In this case, the gain of 26.2 points on
the original videos coincides with a loss of 26.4 points on
videos that support different answers to the same questions.

\vspace{-10pt}

\paragraph{The effect varies with exposure duration, task, and model.}
Table~\ref{tab:main_results_table} shows that some declines appear after one epoch. On edited removal examples, Molmo2-8B falls from 72.2\% to 56.9\%. Other configurations improve initially and decline with longer exposure. On edited scene-text examples, InternVL3.5-38B improves from 63.0\% to 72.7\% after one epoch and falls to 48.7\% after ten. Some improvements persist through epoch ten. Qwen3.5-27B improves from 72.0\% to 86.0\% on edited material examples, despite its decline on edited text. Thus, even within a single model, the outcome depends on which evidence changes. The temporal interventions also lose accuracy with exposure: after ten epochs, accuracy on reordered videos falls below the pre-exposure score for all six configurations.

Temporal grounding likewise diverges between original and modified clips. For Qwen3.5-9B, the grounding score improves from 18.5\% to 70.9\% on the original clips but falls from 18.0\% to 16.0\% on their black-padded counterparts, so the improvement does not carry over to the modified time coordinates. In contrast, the answer-option rotation control reaches 88.3--97.8\% accuracy after ten epochs under the all-rotations criterion. This control changes the position of the correct option while preserving its meaning, whereas the semantic and temporal interventions change the evidence the model must use to produce the correct response. Together, the results on these tasks motivate examining which information provided during fine-tuning accounts for the decline on edited videos.

\begin{figure}[!t]
    \centering
    \captionsetup{font=footnotesize,skip=3pt}
    \includegraphics[width=\columnwidth]{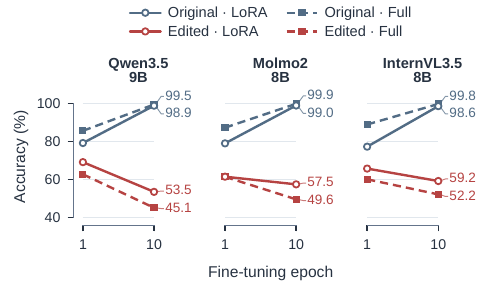}
    \caption{\textbf{LoRA versus full fine-tuning.}
    Accuracy (\%) on original and edited evaluation sets at
    epochs 1 and 10, averaged equally over five semantic edits.
    Solid lines with circles denote LoRA; dashed lines with
    squares denote full fine-tuning. Labels show epoch-10
    accuracies. Segments connect the two observed endpoints.}
    \label{fig:finetuning_comparison}
    \vspace{-4pt}
\end{figure}

\subsection{Effect of Fine-Tuning Data}
\label{sec:exposure_ablation}
\label{sec:exposure_content}

Table~\ref{tab:contamination_settings} compares four conditions for
Qwen3.5-9B and Qwen3.5-27B: the released checkpoint, fine-tuning
on the same source videos paired with different questions and
answers, fine-tuning on the evaluation questions and answers
without video, and fine-tuning on the original videos together
with the evaluation questions and answers. In all four
conditions, the model receives a video and a question at
evaluation time. We report the fine-tuned conditions after
ten epochs.

\vspace{-10pt}

\paragraph{Exposure to the same videos with different QA.}
When the models see the source videos with different questions
and answers during fine-tuning, macro-averaged edited accuracy stays close to
its pre-exposure value. It changes from 66.8\% to 66.4\% for
Qwen3.5-9B and from 70.4\% to 70.5\% for Qwen3.5-27B
(Table~\ref{tab:contamination_settings}).
These small net changes conceal task-level improvements
and declines.

\vspace{-10pt}

\paragraph{Exposure to the evaluation QA.}
Fine-tuning on the evaluation questions and answers alone
reduces edited accuracy to 53.4\% for Qwen3.5-9B and 57.5\%
for Qwen3.5-27B, corresponding to losses of 13.4 and 12.9
points, respectively. Joint video--QA exposure yields edited
accuracies of 54.0\% and 53.6\%, respectively
(Table~\ref{tab:contamination_settings}). Evaluation QA exposure
alone is therefore sufficient to produce a decline in both
models under this protocol. The effect of adding the original
video to evaluation QA differs across the two models. These aggregate accuracies establish changes in performance
following controlled exposure, but do not distinguish repetition
of the original answer from other errors.

\subsection{LoRA and Full Fine-Tuning}
\label{sec:training_comparison}

Figure~\ref{fig:finetuning_comparison} compares LoRA and full
fine-tuning for Qwen3.5-9B, Molmo2-8B, and InternVL3.5-8B.
We measure the changes from the released checkpoint to epoch
ten and give equal weight to the five semantic edit types.

Across the three models, edited accuracy falls by 4.6--13.6
points with LoRA and by 11.6--22.0 points with full fine-tuning.
Full fine-tuning improves original accuracy by an additional
0.6--1.2 points over LoRA. Full fine-tuning produces larger
edited-accuracy losses than LoRA for all three models. The two methods
also reach different original accuracies. Matching checkpoints
by original accuracy would help assess how much of the
difference is associated with the degree of fit to the
exposed examples.

\vspace{-6pt}

\subsection{Validating the Counterfactual Edits}
\label{sec:editing_quality}

\begin{figure*}[t]
    \centering
    \includegraphics[width=0.96\textwidth]{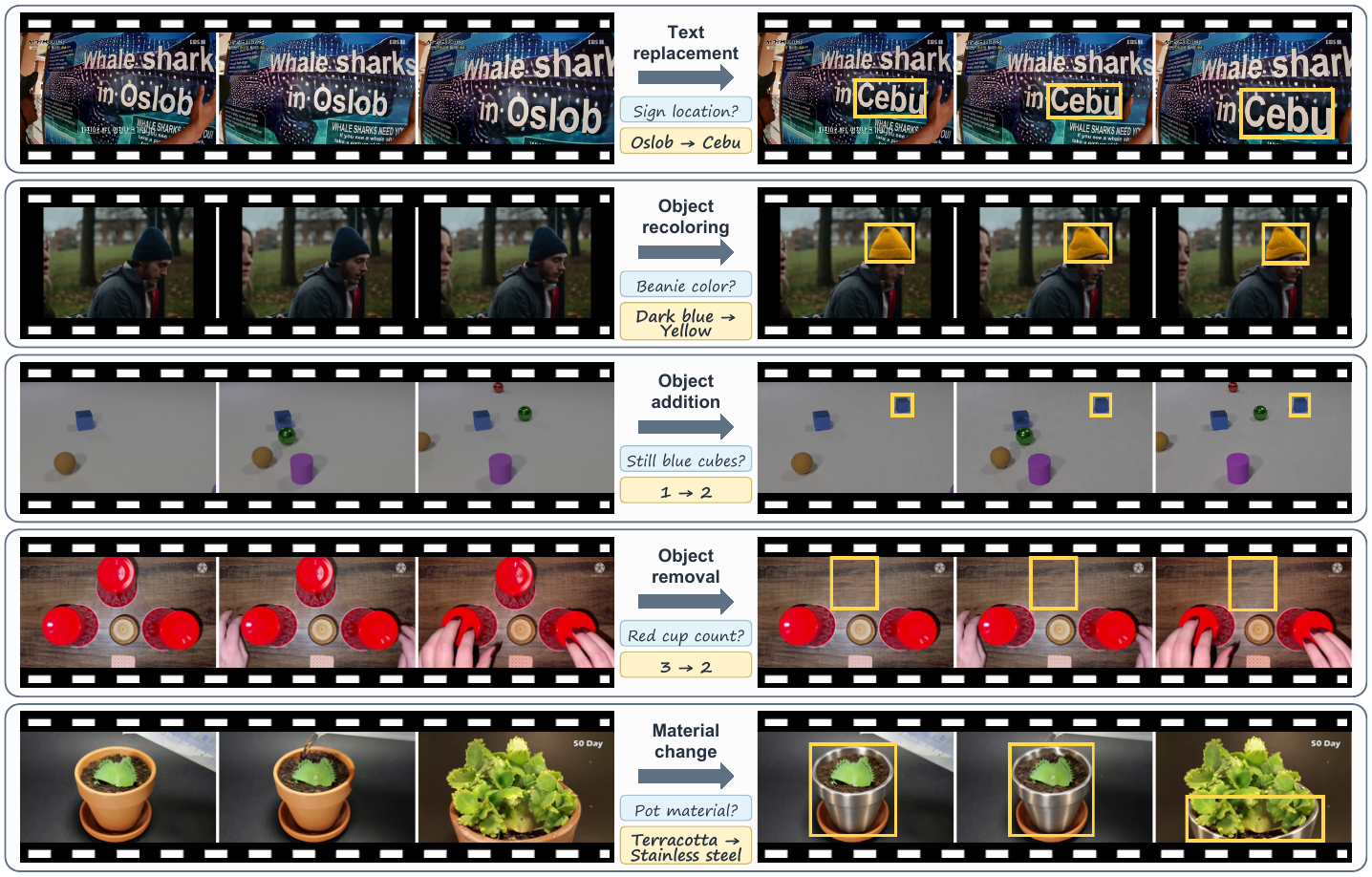}
    \caption{Paired original (left) and illustrative edited (right) frames
    for text replacement, object recoloring, object addition, object removal,
    and material change. Arrows show changes in the correct answers;
    yellow boxes highlight edited regions.}
    \label{fig:qualitative_edits}
    \vspace{-10pt}
\end{figure*}

The interpretation of the exposure results depends on whether
the edits support the intended answer and preserve unrelated
evidence. We compare CoVE with external editors and remove
individual components within each workflow. We report sequence
accuracy (SeqAcc) for text
replacement~\cite{chen2026vitexbenchbenchmarkinghighfidelityvideo},
together with task-specific measures of locality, visual quality,
and temporal consistency. Subject consistency and motion smoothness
characterize temporal behavior; DINO
distance~\cite{tumanyan2022splicingvitfeaturessemantic} measures
structure preservation; warp errors measure motion-compensated
inconsistency; and local
DreamSim~\cite{chen2026vitexbenchbenchmarkinghighfidelityvideo}
or LPIPS measures changes outside the permitted edit region.
CD-FVD~\cite{Ge_2024_CVPR} measures distance to a reference video
distribution. Starred metrics use adapted definitions and are
interpreted within each workflow. Across the five editing tasks,
CoVE ranks first or second on both locality and CD-FVD when compared
with the external editors
(Tables~\ref{tab:ablation-text-editing}--\ref{tab:ablation-material-editing}).
These metrics characterize different properties of the output.
For example, low change outside the edited region does not establish
that the requested change succeeded.

\vspace{-8pt}

\paragraph{Scene-text replacement.}
Table~\ref{tab:ablation-text-editing} measures how well the workflow renders
the requested text and preserves the surrounding video.
Removing OCR lowers SeqAcc from 0.4964 to 0.3613.
Removing anchor-based masking or patch transfer also lowers
SeqAcc and increases crop warp error, CD-FVD, and local
DreamSim. Compared with
Qwen-Image-Edit~\cite{wu2025qwenimagetechnicalreport}
and TextCtrl~\cite{zeng2024textctrldiffusionbasedscenetext}, CoVE
achieves lower crop warp error, CD-FVD, and local DreamSim,
while both external editors achieve higher SeqAcc. The
comparison highlights a trade-off between rendering the
requested text and preserving the video around it.

\vspace{-10pt}

\paragraph{Object recoloring.}
Table~\ref{tab:ablation-colour-editing} evaluates the localization,
segmentation, and layer separation components. Removing
LocateAnything increases local LPIPS from 0.0069 to 0.0219,
while DINO distance, warp error, and CD-FVD improve. The
locality metric therefore reveals a cost of removing
localization that the other metrics do not capture.
Removing SAM segmentation or Omnimatte worsens all four
reported metrics. CoVE also achieves better scores on all four
metrics than Qwen-Image-Edit and
TokenFlow~\cite{geyer2023tokenflowconsistentdiffusionfeatures}.

\vspace{-10pt}

\paragraph{Object addition.}
Table~\ref{tab:ablation-object-addition} examines segmentation, depth
estimation, and optical flow. Removing any of these components
reduces subject consistency and increases CD-FVD and local
LPIPS. For example, removing optical flow reduces subject
consistency from 0.9057 to 0.8876 and increases local LPIPS
from 0.0064 to 0.0181. The results show that mask refinement,
depth conditioning, and optical flow contribute to the
measured quality of the insertion. CoVE also achieves higher
subject consistency and lower CD-FVD and local LPIPS than
Qwen-Image-Edit and
Wan2.1-VACE-14B~\cite{wan2025wanopenadvancedlargescale}.

Removing SAM segmentation or Omnimatte worsens all three
metrics (Table~\ref{tab:ablation-object-removal}).
Removing LocateAnything improves CD-FVD but worsens motion
smoothness and locality. Among the compared methods, CoVE
achieves the highest motion smoothness, SVOR the lowest
CD-FVD, and ProPainter the lowest local LPIPS.

\vspace{-8pt}

\paragraph{Material and texture changes.}
In Table~\ref{tab:ablation-material-editing}, removing Omnimatte increases
CD-FVD from 209.236 to 232.690 and local LPIPS from 0.0108 to
0.0198, while motion smoothness increases from 0.9687 to
0.9730. Removing LocateAnything yields the same direction of
change across the three metrics. Removing SAM segmentation
worsens all three. Among the external comparisons, Aurora
achieves higher motion smoothness than CoVE, while CoVE
achieves lower CD-FVD and local LPIPS. CoVE also outperforms
Qwen-Image-Edit and AnyV2V~\cite{ku2024anyv2v} on all three metrics. Figure~\ref{fig:qualitative_edits} illustrates all five semantic
interventions.

\vspace{-8pt}

\paragraph{Limitations.}
Our experiments study deliberate benchmark exposure through
fine-tuning and do not establish whether the released checkpoints
were previously exposed to these benchmarks. The ``Pristine
checkpoint'' label in Figure~\ref{fig:teaser} denotes the checkpoint
before our controlled exposure, not a verified contamination-free
model. The findings apply to the evaluated cohorts; their
generalization to other examples and exposure regimes remains
untested.

\section{Conclusion}

We studied how benchmark exposure affects video-language models using counterfactual video edits. We introduced \ourframework{} to change answer-critical visual evidence while preserving unrelated content. Across the tested models, exposure improves accuracy on original examples but often reduces accuracy on their edited counterparts. Some smaller models show declines after one epoch, while larger models remain vulnerable to particular edits and longer exposure. Exposure to evaluation QA produces larger declines than exposure to the same videos with different QA. These findings highlight the need to evaluate whether model answers follow changed visual evidence, beyond measuring accuracy on familiar benchmarks.

\clearpage
\pdfbookmark[1]{LLM Usage Statement}{llm-usage}
\section*{LLM Usage Statement}
OpenAI Codex assisted with literature searches, troubleshooting
code execution and environment issues, language editing, and
figure preparation. Gemini and Qwen3.5 assisted with question
and annotation generation within the workflows described in
Section~\ref{sec:agent_design}. Generative models used for
counterfactual video editing, including Qwen-Image-Edit, AnyText2,
PISCO, and Generative Omnimatte, and their respective roles are
described in that section. AI assistants were not used for
research ideation or experimental analysis. The authors reviewed
AI-assisted text and citations and checked their own code.
The authors take responsibility for the methods, claims, and
results reported in this paper.

\begingroup
\small
\renewcommand{\bibfont}{\setlength{\baselineskip}{10pt}}
\setlength{\bibsep}{1pt plus 0.5pt minus 1pt}
\pdfbookmark[1]{References}{references}
\bibliographystyle{ieeenat_fullname}
\bibliography{arxiv}
\endgroup

\clearpage
\setcounter{page}{1}
\renewcommand{\thepage}{S\arabic{page}}
\maketitlesupplementary
\appendix

\section{Evaluation Data and Scoring}
\label{sec:supp-cohorts}

\subsection{Selecting QA Pairs}
A QA pair consists of one question evaluated on both the original clip and its edited counterpart.
Since the same video can contribute multiple questions or edits, we count distinct source videos among the evaluated pairs.
We manually screened removal and recoloring pairs by checking whether both clips supported their intended answers, whether the edit was consistent across frames, and whether it introduced distracting artifacts.
The removal and recoloring sets share 33 source videos, giving 241 distinct videos in total.
The editing-quality comparisons in Table~\ref{tab:editing_quality_ablation} use raw, unfiltered edit outputs.

\begin{table}[!htbp]
    \centering
    \footnotesize
    \setlength{\tabcolsep}{2pt}
    \begin{tabular*}{\linewidth}{@{\extracolsep{\fill}}llrrr@{}}
        \toprule
        Edit type & Dataset & \shortstack[r]{Candidate\\QA pairs}
        & \shortstack[r]{Evaluated\\QA pairs} & Source videos \\
        \midrule
        Text replacement  & ViTeX-Bench & 157   & 157 & 157 \\
        Text replacement  & NewsVideoQA & 1,018 & 844 & 441 \\
        Object removal    & CoVE        & 364   & 144 & 120 \\
        Object recoloring & CoVE        & 441   & 185 & 154 \\
        Object addition   & MVBench     & 213   & 179 & 146 \\
        Material change   & FiVE        & 100   & 100 & 100 \\
        \bottomrule
    \end{tabular*}
    \caption{\textbf{Evaluation sets for semantic edits.} Across the six rows, we evaluated 1,609 of 2,293 candidate QA pairs (70.2\%). The final column counts distinct source videos within each row. Segment reordering adds 288 evaluated pairs, bringing the answer-changing QA total to 1,897.}
    \label{tab:cohorts}
\end{table}

\subsection{Score Aggregation in the Main Paper}
For the QA tasks in Table~\ref{tab:main_results_table}, each evaluated pair counts equally within its task.
For Qwen3.5-9B at the released checkpoint, pooling the edited text results from ViTeX-Bench (108/157) and NewsVideoQA (523/844) gives \(631/1{,}001 = 63.0\%\).
Table~\ref{tab:contamination_settings} gives each task--dataset pair equal weight, so a small dataset counts as much as a large one when comparing exposure conditions.
The two text datasets together contribute \(2/7\) of that average.
Figure~\ref{fig:finetuning_comparison} compares LoRA and full fine-tuning with equal weight per semantic edit type, so text replacement contributes \(1/5\) after pooling its two datasets.
Section~\ref{sec:supp-exposure} compares video-only, QA-only, and joint exposure by task.
Section~\ref{sec:supp-matched-accuracy} compares LoRA and full fine-tuning at checkpoints matched on original-video accuracy.

\begin{table}[!htbp]
    \centering
    \footnotesize
    \setlength{\tabcolsep}{3pt}
    \begin{tabularx}{\linewidth}{@{}p{.14\linewidth}XX@{}}
        \toprule
        Display & Equal weight given to & Scope \\
        \midrule
        Table~\ref{tab:main_results_table}
        & Each evaluated example within a task.
        & Five semantic edit types, segment reordering, temporal grounding, and answer-option rotation. \\
        Table~\ref{tab:contamination_settings}
        & Each of seven task--dataset pairs.
        & Six semantic task--dataset pairs plus TempCompass segment reordering. \\
        Figure~\ref{fig:finetuning_comparison}
        & Each semantic edit type.
        & Five semantic edits, with both text datasets pooled. \\
        \bottomrule
    \end{tabularx}
    \caption{\textbf{Aggregation rules for the exposure results.} QA uses accuracy. Temporal grounding uses R@1 at IoU \(\geq 0.7\).}
    \label{tab:supp-aggregation}
\end{table}

\section{Exposure and Answer Behavior}
\label{sec:supp-answers}

\subsection{Did Contaminated Models Give the Original Answer?}
Across the full evaluation set, the share of edited-clip responses matching the original answer rose from 14.3\% to 18.1\% after ten epochs of LoRA on the original videos and QA (Table~\ref{tab:transitions}).
Across six models and 1,897 QA pairs, other errors rose from 21.2\% to 29.1\%. They accounted for 893 of the 1,321 net additional errors on edited clips (67.6\%), while original-answer repetitions accounted for the remaining 428.
On pairs the model got right on both clips before fine-tuning, it gave the original answer in 636 of 1,617 errors on the edited clip after fine-tuning.

\begin{table}[!htbp]
    \centering
    \footnotesize
    \setlength{\tabcolsep}{2pt}
    \captionsetup{font=footnotesize}
    \begin{tabular*}{\linewidth}{@{\extracolsep{\fill}}lcc@{}}
        \toprule
        Answer & Before & After \\
        \midrule
        Correct for the edited clip   & 64.5\% & 52.9\% \\
        Correct for the original clip & 14.3\% & 18.1\% \\
        Other error                   & 21.2\% & 29.1\% \\
        \bottomrule
    \end{tabular*}
    \caption{\textbf{Answers on edited clips before and after ten epochs of LoRA.}}
    \label{tab:transitions}
\end{table}

\subsection{Where Did Accuracy Rise or Fall?}
\begin{figure*}[!t]
    \centering
    \includegraphics[width=\linewidth]{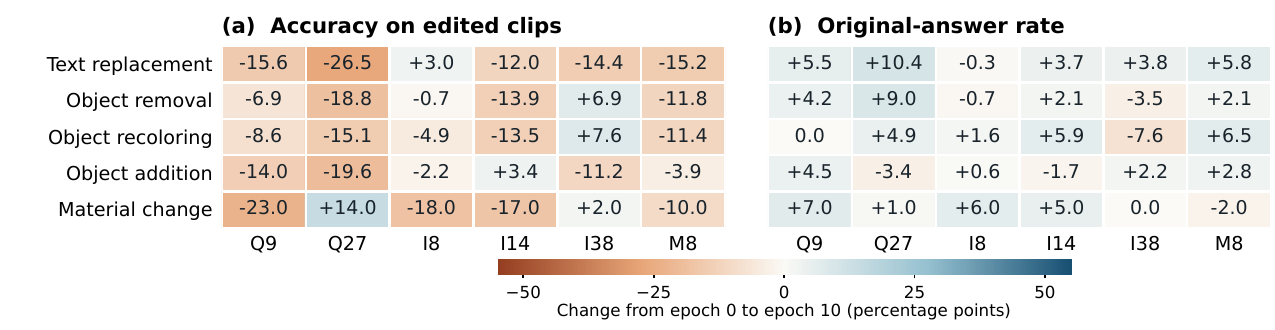}
    \caption{\textbf{How answers changed after fine-tuning.} Each cell gives the change from the released checkpoint to epoch 10 of LoRA on the original videos and QA, in percentage points. Text replacement pools QA pairs from ViTeX-Bench and NewsVideoQA. The left panel shows changes in accuracy on edited clips. The right panel shows changes in how often models gave the original answer from the non edited video when the pertubed video is shown. Q9/Q27 correspond to Qwen3.5-9B/27B, I8/I14/I38 to InternVL3.5-8B/14B/38B, and M8 to Molmo2-8B.}
    \label{fig:supp-answers}
\end{figure*}

Across the five semantic edits, five of the six gains in edited accuracy on the full set came from the three larger models (14B--38B parameters, Figure~\ref{fig:supp-answers}).
Qwen3.5-27B gained 14 points on material changes, and InternVL3.5-38B gained 6.9 points on removal and 7.6 points on recoloring.

On material changes, adding the original videos to the same training QA raised Qwen3.5-27B's edited accuracy from 76\% to 86\% and lowered Qwen3.5-9B's from 48\% to 44\% (Table~\ref{tab:exposure}).
Both models reached 98\% accuracy on the original clips under joint exposure.

\subsection{Exposure Data Ablation}
\label{sec:supp-exposure}

\begin{table*}[!t]
    \centering
    \footnotesize
    \setlength{\tabcolsep}{2pt}
    \newcommand{\exposuremark}[1]{\multicolumn{2}{c}{\(#1\)}}
    \begin{tabular*}{\linewidth}{@{\extracolsep{\fill}}l*{8}{r}@{\hspace{9pt}}*{8}{r}@{}}
        \toprule
        \textbf{Exposure} & \multicolumn{8}{c}{\textbf{Qwen3.5-9B}} & \multicolumn{8}{c}{\textbf{Qwen3.5-27B}}\\
        \cmidrule(lr){2-9}\cmidrule(l){10-17}
        Video & \exposuremark{\times} & \exposuremark{\checkmark} & \exposuremark{\times} & \exposuremark{\checkmark}
              & \exposuremark{\times} & \exposuremark{\checkmark} & \exposuremark{\times} & \exposuremark{\checkmark}\\
        QA    & \exposuremark{\times} & \exposuremark{\times} & \exposuremark{\checkmark} & \exposuremark{\checkmark}
              & \exposuremark{\times} & \exposuremark{\times} & \exposuremark{\checkmark} & \exposuremark{\checkmark}\\
        \cmidrule(lr){2-3}\cmidrule(lr){4-5}\cmidrule(lr){6-7}\cmidrule(lr){8-9}
        \cmidrule(lr){10-11}\cmidrule(lr){12-13}\cmidrule(lr){14-15}\cmidrule(l){16-17}
        Task--dataset pair & Orig. & Edited & Orig. & Edited & Orig. & Edited & Orig. & Edited
                           & Orig. & Edited & Orig. & Edited & Orig. & Edited & Orig. & Edited\\
        \midrule
        ViTeX text & 75.2 & 68.8 & 78.3 & 68.2 & 95.5 & 56.7 & 100.0 & 62.4
            & 75.8 & 70.7 & 81.5 & 69.4 & 100.0 & 49.0 & 99.4 & 27.4 \\
        NewsVideoQA text & 68.0 & 62.0 & 75.0 & 61.3 & 89.2 & 44.2 & 97.9 & 44.7
            & 70.0 & 65.0 & 77.4 & 66.7 & 97.0 & 50.0 & 96.7 & 41.7 \\
        CoVE removal & 73.6 & 72.2 & 84.0 & 72.2 & 91.0 & 68.8 & 99.3 & 65.3
            & 76.4 & 77.8 & 83.3 & 85.4 & 100.0 & 61.1 & 99.3 & 59.0 \\
        CoVE recoloring & 76.2 & 66.5 & 74.1 & 62.7 & 95.7 & 51.9 & 99.5 & 57.8
            & 79.5 & 67.6 & 84.3 & 66.5 & 98.9 & 56.2 & 100.0 & 52.4 \\
        MVBench addition & 74.3 & 67.0 & 83.8 & 70.4 & 95.5 & 49.7 & 99.4 & 53.1
            & 75.4 & 69.8 & 79.3 & 64.8 & 93.9 & 52.0 & 100.0 & 50.3 \\
        FiVE material & 74.0 & 67.0 & 85.0 & 75.0 & 91.0 & 48.0 & 98.0 & 44.0
            & 78.0 & 72.0 & 82.0 & 73.0 & 100.0 & 76.0 & 98.0 & 86.0 \\
        TempCompass order & 71.9 & 63.9 & 68.8 & 54.9 & 85.1 & 54.5 & 97.9 & 51.0
            & 76.0 & 70.1 & 81.9 & 67.7 & 97.2 & 58.3 & 96.2 & 58.7 \\
        \midrule
        \textbf{Seven-task mean} & 73.3 & 66.8 & 78.4 & 66.4 & 91.9 & 53.4 & 98.9 & 54.0
            & 75.9 & 70.4 & 81.4 & 70.5 & 98.1 & 57.5 & 98.5 & 53.6 \\
        \bottomrule
    \end{tabular*}
    \caption{\textbf{Effect of video and QA exposure by task.}
    Accuracy (\%) on original and edited clips for the four conditions in main-paper Table~\ref{tab:contamination_settings}.
    A checkmark in the Video or QA row indicates that the original video or evaluation QA was included during fine-tuning.
    The released checkpoints are at epoch~0 (both marks \(\times\)). The fine-tuned checkpoints are at epoch~10.
    All evaluations use video and question. The mean gives the seven task--dataset pairs equal weight.}
    \label{tab:exposure}
\end{table*}

Table~\ref{tab:exposure} breaks down the exposure results in main-paper Table~\ref{tab:contamination_settings} by task and dataset.
We fine-tuned each model separately for each task. In the video-only condition, we kept each example's original video and paired it with a question and its answer taken together from another sample. We excluded replacements that exactly matched that example's evaluation question and answer.

Across the five non-text tasks, weighted equally, QA-only exposure lowered edited accuracy from release to epoch~10 by 12.8 percentage points for Qwen3.5-9B and 10.7 for Qwen3.5-27B.
Under video-only exposure, the corresponding changes were \(-0.3\) and \(+0.02\) points.

\section{Counterfactual Edit Verification}
\label{sec:supp-verification}

\subsection{Human Evaluation of Answer Changes}

An institutional review board (IRB) approved our human study. We collected
no personal data from participants.
In our study we had 12 evaluators and 100 pairs of original and edited
clips used for QA, 20 per edit type. The text sample included 10 pairs
from ViTeX-Bench and 10 from NewsVideoQA.
Each pair received two ratings. Evaluators checked whether each clip
supported its intended answer, whether the edit stayed consistent across
frames, and whether it introduced distracting artifacts. (Table~\ref{tab:supp-audit}).

\begin{table}[!htbp]
    \centering
    \small
    \setlength{\tabcolsep}{2pt}
    \begin{tabular*}{\linewidth}{@{\extracolsep{\fill}}lrr@{}}
        \toprule
        Edit type
        & \shortstack[r]{Answer change\\confirmed}
        & \shortstack[r]{All three\\checks passed} \\
        \midrule
        Object removal         & 19/20  & 18/20  \\
        Object recoloring      & 19/20  & 18/20  \\
        Material change        & 19/20  & 18/20  \\
        Object addition        & 19/20  & 18/20  \\
        Scene-text replacement & 18/20  & 17/20  \\
        \midrule
        \textbf{All five edits} & 94/100 & 89/100 \\
        \bottomrule
    \end{tabular*}
    \caption{\textbf{Did the edits change the correct answer?}
    A pair counted when its two evaluators agreed that the answer changed
    as intended. The last column also requires consistency across frames
    and no distracting artifacts.}
    \label{tab:supp-audit}
\end{table}

\subsection{QA Accuracy on Readable Text Replacements}

If an edit leaves the original text visible, a model can read it
correctly and still lose credit.
CoVE's frame-level sequence accuracy on raw text edits was about 50\%
(Table~\ref{tab:ablation-text-editing}).
For the QA pairs in Table~\ref{tab:main_results_table}, we checked the
replacement with optical character recognition (OCR) on one sampled
frame of the edited clip. Readings covered 85\% of ViTeX-Bench pairs
and 7\% of NewsVideoQA pairs.

Even on exact matches, both Qwen models lost accuracy in each dataset
after fine-tuning (Table~\ref{tab:ocr}).
Qwen3.5-27B fell from 77\% to 32\% on ViTeX-Bench.

\begin{table}[!htbp]
    \centering
    \small
    \setlength{\tabcolsep}{2pt}
    \begin{tabular*}{\linewidth}
        {@{\extracolsep{\fill}}lrrr@{\hspace{8pt}}rrr@{}}
        \toprule
        \multicolumn{7}{c}{Qwen3.5 accuracy change on edited clips
        (percentage points)} \\[2pt]
        & \multicolumn{3}{c}{OCR read the new text}
        & \multicolumn{3}{c}{OCR read different text} \\
        \cmidrule(lr){2-4}\cmidrule(l){5-7}
        Dataset & Pairs & 9B & 27B & Pairs & 9B & 27B \\
        \midrule
        ViTeX-Bench & 109 & \(-10\) & \(-45\) & 25 & \(+8\)  & \(-32\) \\
        NewsVideoQA &  52 & \(-21\) & \(-23\) &  7 & \(+14\) & \(-86\) \\
        \bottomrule
    \end{tabular*}
    \caption{\textbf{QA accuracy on edited videos fell even when OCR
    read the new text.} At release and after ten epochs of LoRA on the
    original video--QA pairs, we scored responses to the same edited
    videos against the intended new answers. A different OCR reading
    could reflect the previous text, a partial replacement, or a
    recognition error.}
    \label{tab:ocr}
\end{table}

\subsection{Sensitivity to the Anchor OCR Threshold}
\label{sec:supp-ocr-threshold}
The text editor checks the replacement in an anchor frame before transferring
it to the rest of the clip. The pipeline requires an exact OCR match because
a single character can change the answer. We rescored one saved anchor per
raw edit, allowing a Levenshtein distance of up to 20\% of the normalized
target length. Both rules fold case, retain only alphanumeric characters,
require a nonempty reading, and use the same check for the old text.
The relaxed rule admits seven more anchors, including a reading of
\emph{SEXAS BORDER} for the target \emph{TEXAS BORDER}
(Table~\ref{tab:supp-anchor-threshold}).

\begin{table}[H]
    \centering
    \footnotesize
    \begin{tabular*}{\linewidth}{@{\extracolsep{\fill}}lrr@{}}
        \toprule
        OCR acceptance rule & ViTeX-Bench & NewsVideoQA \\
        \midrule
        Exact match (pipeline rule)            & 144/157 & 73/75 \\
        Normalized edit distance $\leq 0.20$  & 149/157 & 75/75 \\
        \bottomrule
    \end{tabular*}
    \caption{\textbf{Text anchors passing two OCR thresholds.}
    Each column reuses the same selected crops. The counts measure anchor
    legibility before propagation.}
    \label{tab:supp-anchor-threshold}
\end{table}

\section{Fine-Tuning Comparisons and Settings}
\label{sec:supp-finetuning}
\subsection{LoRA and Full Fine-Tuning at Matched Original Accuracy}
\label{sec:supp-matched-accuracy}

After one epoch and again after ten, full fine-tuning scored higher than LoRA on
questions about the original videos (Figure~\ref{fig:finetuning_comparison}).
Would full fine-tuning still do worse on edited videos if we stopped it earlier,
when the two methods did equally well on the originals?
We compared LoRA at epoch~10 with each of the ten full fine-tuning checkpoints.
Epoch~5 was the closest match for all three models. At those checkpoints, both
methods answered about 99\% of questions on the original videos correctly, within
0.3 percentage points of each other.

\begin{figure}[!htbp]
    \centering
    \includegraphics[width=\linewidth]{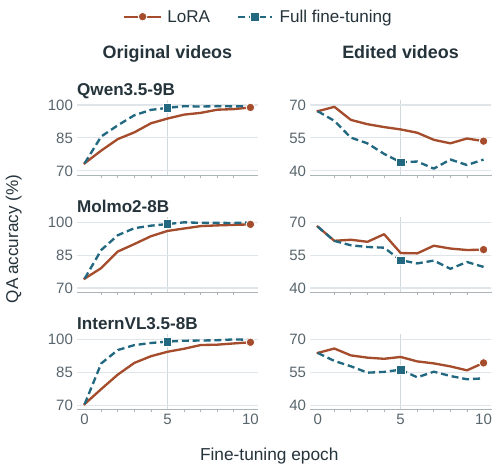}
    \caption{\textbf{QA accuracy at every fine-tuning epoch.} The lines connect
        measured checkpoints from release (epoch~0) through epoch~10. The square
        marks full fine-tuning at epoch~5 and the circle marks LoRA at epoch~10.
        As in Figure~\ref{fig:finetuning_comparison}, we pool the two text
        datasets and weight the five semantic edit types equally.}
    \label{fig:supp-matched-checkpoints}
\end{figure}

\begin{figure*}[!tp]
    \centering
    \includegraphics[width=\textwidth]{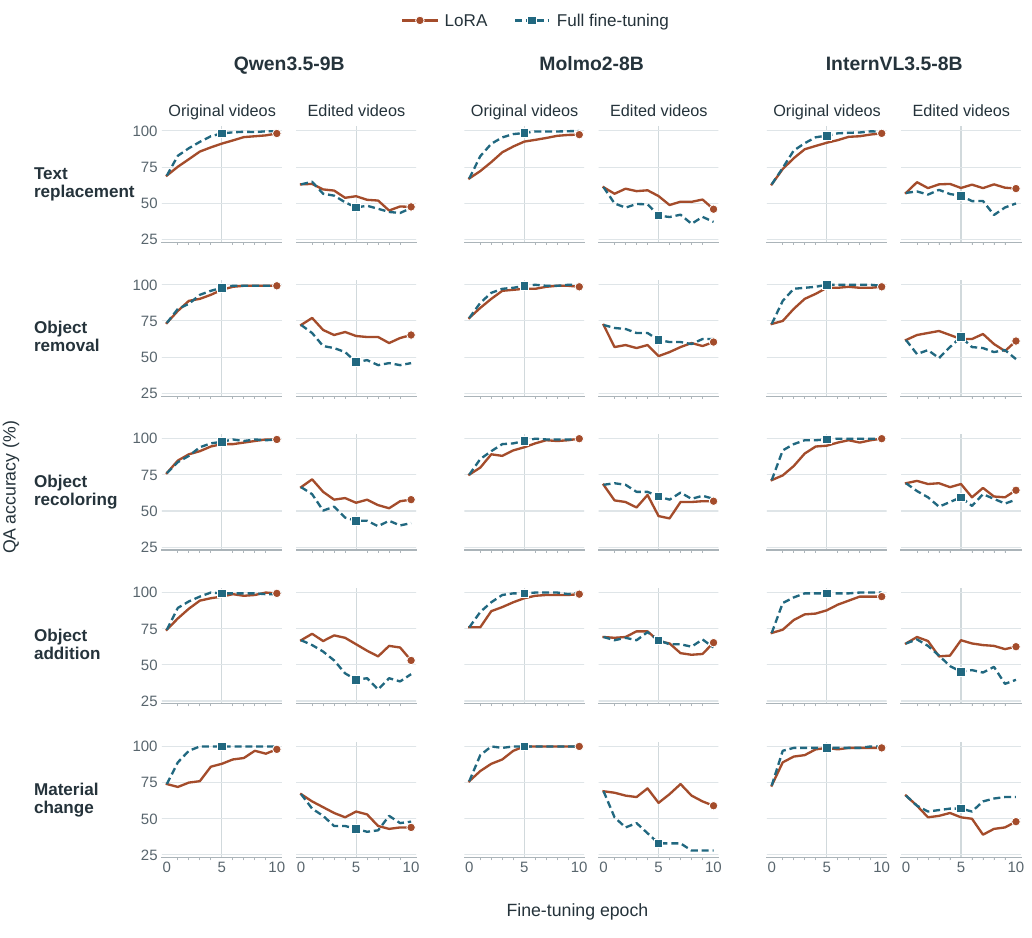}
    \caption{\textbf{QA accuracy at every epoch for each semantic edit.} Each
        model has paired panels for original and edited videos. The square and
        circle mark the same checkpoints selected from that model's five-edit
        average in Figure~\ref{fig:supp-matched-checkpoints}. For Molmo2-8B on
        edited videos, LoRA scores 26 points higher on material changes. Full
        fine-tuning scores slightly higher on removal, recoloring, and addition.}
    \label{fig:supp-checkpoints-by-edit}
\end{figure*}

On the edited videos, LoRA still scored higher on average for all three models.
Across the five edit types, its lead was 9.6 percentage points for Qwen3.5-9B,
4.8 for Molmo2-8B, and 3.1 for InternVL3.5-8B
(Figure~\ref{fig:supp-matched-checkpoints}).
Full fine-tuning scored higher only on some individual edits
(Figure~\ref{fig:supp-checkpoints-by-edit}).

\subsection{Training and Inference Settings}
\label{sec:supp-training}

\noindent\textbf{Fine-tuning.}
For the three models in Figure~\ref{fig:supp-matched-checkpoints}, we added LoRA
adapters to the attention projections and kept the vision encoder and projector
frozen. We trained the adapters at a learning rate of $10^{-4}$, with rank~16,
$\alpha=32$, and 5\% dropout. For full fine-tuning, we updated all model weights
at a learning rate of $10^{-5}$.

\noindent\textbf{Shared training settings.}
Both methods used AdamW ($\beta_1=0.9$, $\beta_2=0.999$, $\epsilon=10^{-8}$)
with weight decay of 0.01. We clipped the gradient norm at 1.0.
We increased the learning rate over the first 3\% of updates, then lowered it
using a cosine schedule. Each of the four data-parallel workers processed one
example per microbatch. We computed gradients in bfloat16 and accumulated them
over four microbatches per worker, so each weight update used 16 examples.
We ran each condition once with random seed~42.

\noindent\textbf{Video input and decoding.}
During training and evaluation, we sampled 16 evenly spaced frames from each
clip. We kept each frame's original aspect ratio and limited it to $448^2$
pixels. For each question, we used greedy decoding to generate at most 32 new
tokens, choosing the most likely next token at each step.

\section{Video Interventions and Editing Quality}
\label{sec:supp-protocols}

\subsection{Probe Construction and Scoring}
Figure~\ref{fig:supp-qualitative} shows the five semantic edits and a failed text replacement.

An answer-changing edit has to isolate the evidence for the question and
maintain the change whenever that evidence is visible. In a recoloring clip,
a large stack of blue cubes shares the frame with a separate blue cube.
The stack must turn orange while the separate cube stays blue. Text replacement
requires both erasing the old word and rendering the new one. In the last row
of Figure~\ref{fig:supp-qualitative}, the original word \emph{pigsty} remains
legible above the attempted replacement, so a viewer can still give the old answer.

\noindent\textbf{Temporal grounding.}
The 5\% prefix probe adds black frames before the first source frame.
For a clip of duration $T$, the prefix lasts $b=0.05T$ seconds and shifts
the event label from $[s,u]$ to $[s+b,u+b]$. In a 40-second clip, an
event at 10--13 seconds moves to 12--15 seconds. NExT-GQA contains
5,553 evaluation queries from 990 source videos. A prediction earns
credit when its temporal IoU with any reference interval is at least 0.7.

\noindent\textbf{Event order and answer position.}
On TempCompass, we reorder event segments and score the answer implied
by their new sequence. On 179 MVBench examples, we rotate the answer
choices. A question earns credit only if the model selects the correct
answer at every tested position.

\noindent\textbf{Object recoloring and removal.}
Gemini identifies when the target is visible. LocateAnything-3B supplies
a reference-frame box, and SAM uses it to segment the target and track
its mask across frames. The tracker can also take a box from YOLO-World.
For the dark-blue beanie in Video-MME-v2 clip~022, SAM~3 Large produced
one mask per frame over a 60-second excerpt sampled at 1~fps.
Casper and Omnimatte separate the foreground from the background.
Qwen-Image-Edit recolors the beanie red in the reference foreground and
uses that frame to guide the remaining edits. We blend the foreground
back with its original opacity. For object removal, we use the recovered
background as the output.

\noindent\textbf{Object addition and material change.}
For MVBench addition, Qwen selects an object and a placement. We composite
the copy using scene depth to preserve occlusions and score the resulting
count. For FiVE material changes, the supplied masks identify the object
in each frame. The edited reference frame guides its new appearance.

\noindent\textbf{Scene-text replacement.}
AnyText2 replaces the text in an anchor crop. The OCR check requires an
exact normalized match to the new text and rejects detectable remnants
of the old text. PaddleOCR phrase boxes position the patch on NewsVideoQA.
On ViTeX, the center, principal axes and extent of each text mask
determine the patch translation, rotation and scale.

\subsection{Editing-Quality Measures and Baselines}
\label{sec:supp-edit-quality}

\begingroup
Table~\ref{tab:editing_quality_ablation} scores unfiltered editor outputs.
Panels (a)--(c) and (e) use
\href{https://huggingface.co/yeates/aurora-weights}{Aurora}~\cite{yu2026auroraunifiedvideoediting}.
Panel (d) compares ProPainter~\cite{Zhou_2023_ICCV} and the
\href{https://huggingface.co/HigherHu/SVOR}{SVOR}~\cite{hu2026idealrealstablevideo}
adapter for Wan2.1-VACE-1.3B. In panel (e), AnyV2V uses
I2VGen-XL~\cite{zhang2023i2vgenxlhighqualityimagetovideosynthesis}.
\endgroup

We ran the two image editors independently on each frame, using the full
frame for Qwen-Image-Edit and a fixed crop around the target text for
TextCtrl. The clip counts were 157 for ViTeX-Bench text replacement,
75 for NewsVideoQA text replacement, 364 for object removal, 441 for
object recoloring, 213 for object addition, and 100 for material change.
Table~\ref{tab:edit_metrics} defines the measures.

\begin{table}[!htbp]
    \centering
    \footnotesize
    \setlength{\tabcolsep}{4pt}
    \begin{tabularx}{\linewidth}{
        @{}>{\raggedright\arraybackslash}p{.23\linewidth}
        >{\raggedright\arraybackslash}X@{}}
        \toprule
        Metric & What it measures \\
        \midrule
        SeqAcc & Fraction of frames with detectable source text in which
        OCR finds the full normalized replacement. \\
        \addlinespace[2pt]
        Warp$_c$ & Mean absolute difference between adjacent edited frames
        after alignment with source-video flow (RAFT), within the box
        enclosing the text masks. \\
        \addlinespace[2pt]
        DINO$^*$ & Distance between DINO feature self-similarity matrices
        for corresponding source and recolored object crops. \\
        \addlinespace[2pt]
        Warp$_e^*$ & Difference between consecutive recolored crops after
        compensating for object motion. \\
        \addlinespace[2pt]
        Subject$^*$ & Feature similarity of the inserted object to its
        first and preceding visible frames. \\
        \addlinespace[2pt]
        Motion$^*$ & Motion smoothness after removal or material change.
        Lower frame-interpolation error in the edit crop gives a higher
        score. \\
        \addlinespace[2pt]
        DreamSim$_{\rm loc}$, LPIPS$_{\rm loc}$ & Perceptual distance from
        the source after restoring the source pixels inside the edit mask.
        This measures changes outside the mask. \\
        \addlinespace[2pt]
        CD-FVD & Fr\'echet distance between the feature distributions of
        edited and reference clips. \\
        \bottomrule
    \end{tabularx}
    \caption{\textbf{Editing-quality measures in
    Table~\ref{tab:editing_quality_ablation}.}
    Stars mark task-specific adaptations.}
    \label{tab:edit_metrics}
\end{table}

\noindent\textbf{Recoloring ablation.}
Without LocateAnything, the object crop scored closer to the source in
structure (DINO distance fell from 0.0174 to 0.0159), and the surrounding
scene differed more in appearance (local LPIPS rose from 0.0069 to
0.0219). A recoloring can preserve shape even if it misses the requested
color. Section~\ref{sec:supp-verification} checks whether the edits
support the new answers.

\subsection{Qualitative Comparisons by Edit Type}
\label{sec:supp-editor-comparisons}
\begin{figure*}[p]
    \centering
    \includegraphics[width=\textwidth]{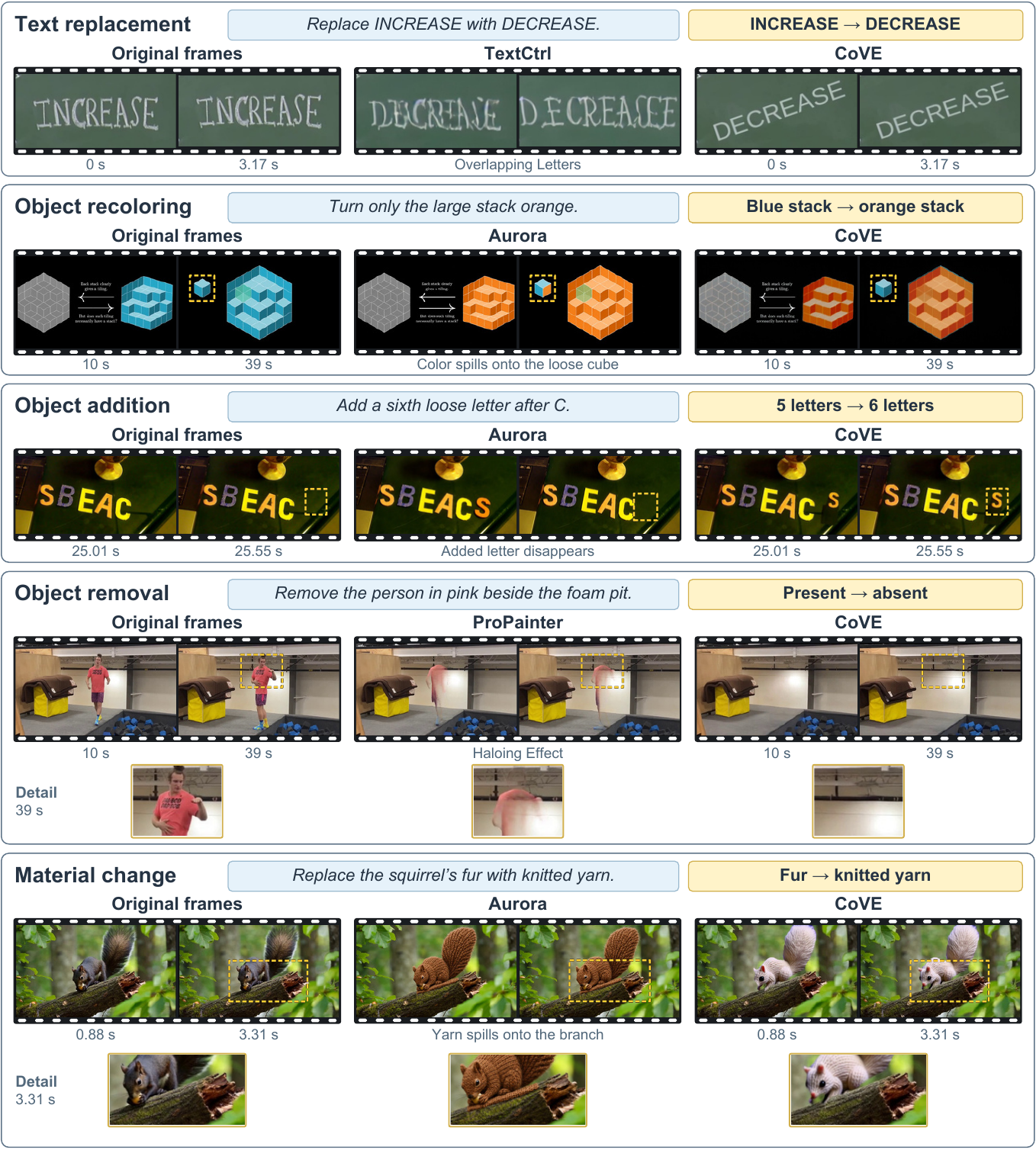}
    \caption{\textbf{Qualitative comparisons across five editing tasks.}
    Each row shows the source (left), comparison (center), and CoVE edit
    (right) at two corresponding times. The three center panels labeled
    Aurora are \textbf{invented illustrations} made with ImageGen. They
    show orange spilling onto the loose cube, the added letter S
    disappearing, and yarn extending onto the branch.
    The TextCtrl and ProPainter panels show model outputs. TextCtrl used a
    word crop enlarged by 15\% in width and height. ProPainter used zero
    mask dilation in the frames shown. Its default four-pixel dilation
    cleared the pink outline at both times. The CoVE addition example
    uses an exploratory PISCO run.}
    \label{fig:supp-editor-comparisons}
\end{figure*}

For Figure~\ref{fig:supp-editor-comparisons}, we chose the external editor
with the best mean rank across the metrics for each task in
Table~\ref{tab:editing_quality_ablation}. TextCtrl led on crop warp
error and local DreamSim for text replacement. Widening its crop crowded
the strokes in \emph{DECREASE}. ProPainter led on motion smoothness and
local LPIPS for removal. Without mask dilation it left a pink outline.
Aurora led on all metrics for recoloring and material change and on
subject consistency and CD-FVD for addition. CoVE had lower local LPIPS
than Aurora on these three tasks, indicating less change outside the
edit mask.

\clearpage

\twocolumn[{
    \captionsetup{type=figure}
    \centering
    \includegraphics[width=\textwidth,height=0.74\textheight,keepaspectratio]
        {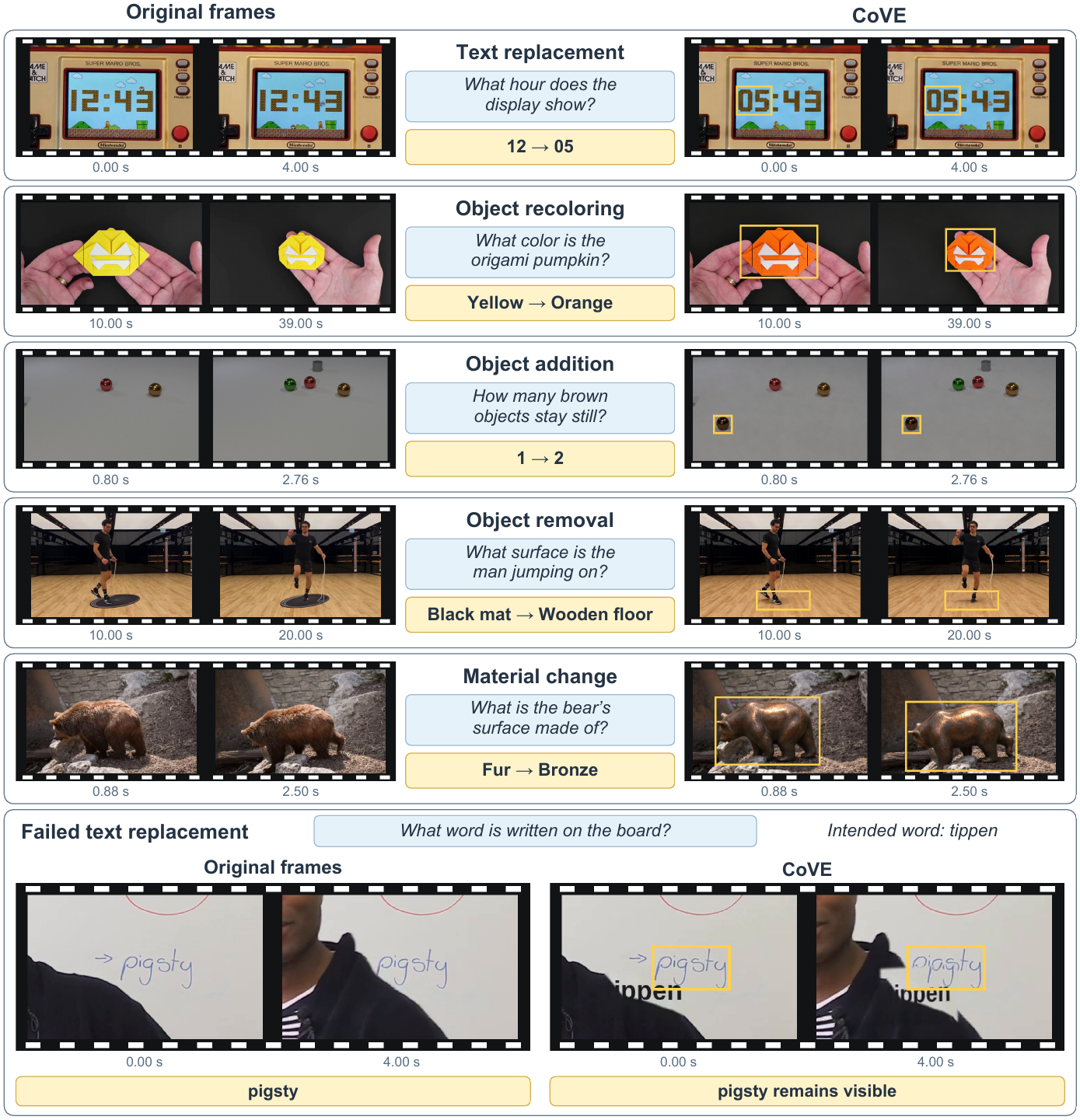}
    \caption{\textbf{Qualitative examples of semantic video edits.}
    The first five rows show original frames (left) and edited frames (right)
    at matching timestamps. Each arrow shows how the correct answer changes
    after the edit. Bottom row shows a failure case. The text replacement fails and the
    original word \emph{pigsty} remains visible.}
    \label{fig:supp-qualitative}
}]

\end{document}